\pdfoutput=1
\documentclass[twocolumn, 10pt, a4paper]{article}

\usepackage[utf8]{inputenc}       
\usepackage[margin=0.75in]{geometry} 
\usepackage{amsmath, amssymb}     
\usepackage{graphicx}             
\usepackage{booktabs}             
\usepackage[numbers,sort&compress]{natbib}
\usepackage{enumitem}
\usepackage{microtype}            
\usepackage{fourier}              
\usepackage{textcomp}             
\usepackage[table]{xcolor}
\usepackage{url}
\usepackage{algorithm}
\usepackage{algpseudocode}
\title{\textbf{KDBoost: Probabilistic Boosting with Domain Kernels for Interpretable Scientific Prediction}}
\author{%
\textbf{Jonas Verhellen\textsuperscript{1,3,*}, Timothy De Deyn\textsuperscript{2}, Arnault-Quentin Vermillet\textsuperscript{3} and Albert J.\ Kooistra\textsuperscript{1,3}} \\[0.3em]
{\small \textsuperscript{1}Department of Drug Design and Pharmacology, University of Copenhagen, Copenhagen, Denmark} \\[0.3em]
{\small \textsuperscript{2}Department of Mathematics, Universit\'e libre de Bruxelles (ULB), Brussels, Belgium} \\[0.3em]
{\small \textsuperscript{3}Centre for Pharmaceutical Data Science Education, University of Copenhagen \& University of Southern Denmark,} \\
{\small Copenhagen \& Odense, Denmark}\\[0.45em]
{\small \textsuperscript{*}Correspondence: \texttt{jonas.verhellen@sund.ku.dk}}
}
\date{\small \today}
\begin{document}

\twocolumn[
  \begin{@twocolumnfalse}
  \maketitle
  \begin{abstract}
Scientific datasets are often small, with only tens to hundreds of observations. Yet each observation typically pairs tabular covariates with a domain object that has a natural notion of similarity, such as a molecular structure, a spatial location, a gravitational waveform or a neural spike train. Flattening these objects into engineered features invites overfitting in small samples, while ignoring them sacrifices accuracy and leaves uncertainty estimates unaware of how far a query lies from the training data. We introduce kernel-distributional boosting (KDBoost), which fits covariate-dependent predictive distributions and domain-kernel Gaussian processes jointly under a single likelihood, updating boosted trees through the correlated Fisher information. Boosted trees capture covariate effects, while pairwise kernels let each domain object keep its native form; additive kernel components allow several representations, including learned embeddings, to contribute jointly while remaining distinct. On four benchmarks spanning economics, chemistry, astrophysics and neuroscience, KDBoost improves point and probabilistic accuracy over tree-based and kernel-based baselines, including under distribution shift. Each prediction is attributable to specific reference observations and representations, and its uncertainty decomposes into epistemic and aleatoric contributions.
\end{abstract}
  \vspace{0.8cm}
  \end{@twocolumnfalse}
]


\section*{Introduction}

Scientific prediction often draws on more than a single table of measured covariates. Observations often carry domain representations that encode meaningful relationships between them: molecules can be compared through chemical fingerprints, geographical regions through spatial coordinates, physical systems through waveform structure and neural recordings through spike-train dynamics. A domain kernel converts such a representation into pairwise covariance, defining a Gaussian-process component that induces dependence between similar observations \citep{rasmussen2006gaussian}, which we refer to as structured similarity dependence. Whereas measured covariates capture attributes of each observation in isolation, this similarity dependence can carry additional predictive information, particularly in small-to-medium experimental datasets. At the same time, predictive uncertainty may vary with experimental conditions, sampling density, or measurement quality. Learning from such data therefore requires more than a flexible model for the conditional mean. It requires a probabilistic framework in which nonlinear covariate effects, heterogeneous uncertainty and relationships between observations can jointly inform the predictive distribution.

Tree boosting and kernel methods address complementary parts of this problem. Boosted trees learn flexible nonlinear functions from heterogeneous tabular covariates and have become a strong default for supervised learning \citep{friedman2001greedy,chen2016xgboost}. Their standard formulation, however, treats observations as conditionally independent and is primarily designed for point prediction. Gaussian processes instead use kernels to encode relationships between observations and provide coherent probabilistic predictions \citep{rasmussen2006gaussian}, but their mean and noise models are often less flexible than modern tree ensembles for heterogeneous tabular covariates. In many scientific applications, these two sources of structure coexist: measured attributes explain part of the response, while similarity between observations captures additional information that is not well expressed through those attributes alone. Neither approach therefore provides a complete solution when nonlinear covariate effects, observation-specific uncertainty, and scientifically defined relationships must all contribute to prediction.

\begin{figure*}[h!]
\centering
\includegraphics[width=\textwidth]{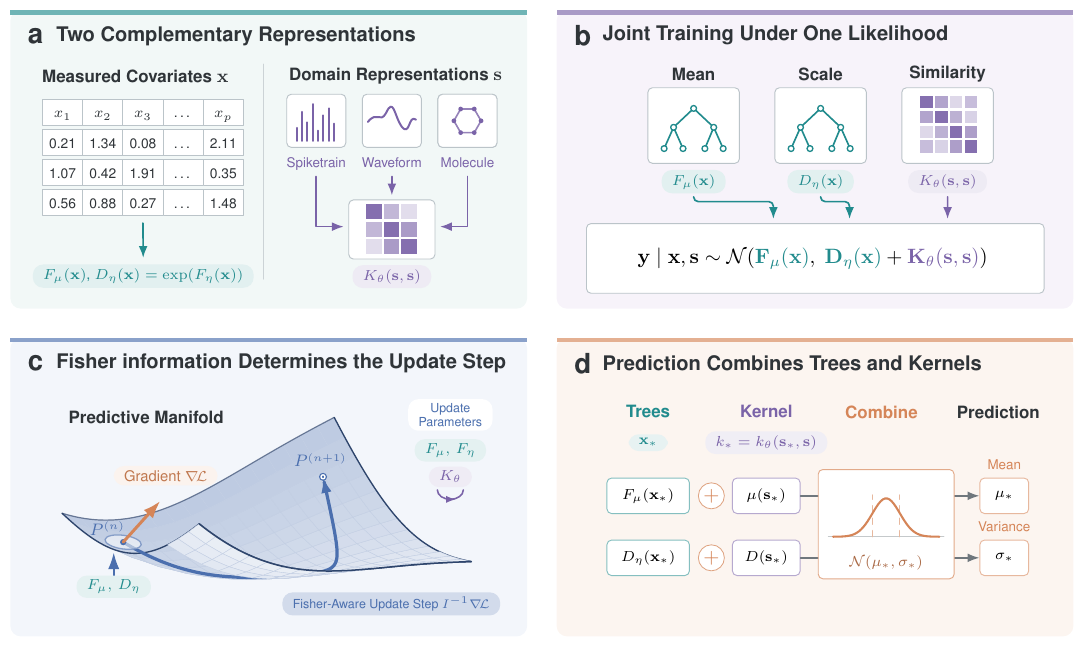}
\caption{\textbf{Overview of kernel-distributional boosting (KDBoost).}
\textbf{a}, Measured covariates enter boosted mean and scale functions, whereas domain representations define pairwise kernel similarities.
\textbf{b}, The boosted distributional and Gaussian-process components are estimated jointly under a common probabilistic model.
\textbf{c}, The gradient is transformed by the Fisher information $\mathbf{I}$ of the complete predictive distribution to update $F_\mu$ and $F_\eta$ while incorporating kernel-induced dependence between observations, with $K_\theta$ updated periodically (Methods).
\textbf{d}, Prediction combines tree-derived local effects with conditional Gaussian-process contributions to the predictive mean and variance.}
\label{fig:framework}
\end{figure*}

Related traditions include geostatistical regression kriging \citep{odeh1995kriging,hengl2007kriging}, distributional boosting and GAMLSS frameworks \citep{mayr2012gamboostlss,marz2022lightgbmlss}, and domain-kernel Gaussian processes for molecules \citep{griffiths2023gauche}. Previously developed probabilistic boosting frameworks provide two complementary starting points for this problem. GPBoost combines tree boosting with Gaussian processes or grouped random effects, allowing nonlinear covariate effects to be learned together with correlated latent structure \citep{sigrist2022gpboost}. NGBoost approaches probabilistic prediction from the distributional side, representing multiple parameters of a response distribution, such as its location and scale, as boosted functions and using natural-gradient updates based on the Fisher information of the predictive distribution \citep{duan2020ngboost}. These approaches therefore extend boosting along complementary axes: GPBoost introduces Gaussian-process or random-effect dependence between observations, whereas NGBoost allows multiple parameters of the predictive distribution to vary flexibly with covariates. The natural concluding step is to combine both capabilities, so that covariate-dependent distributional parameters and GP-induced structured similarity dependence are learned jointly within the Fisher information of a single correlated predictive model.

Here we introduce kernel-distributional boosting (KDBoost), which couples distributional tree boosting with structured similarity dependence in a single probabilistic model (Fig.~\ref{fig:framework}). Boosted trees learn covariate-dependent parameters of the response distribution, whereas domain kernels define a Gaussian-process component that captures residual dependence through one or more domain representations. Both components, including their variance terms, are estimated jointly under a common likelihood. Extending the natural-gradient principle \citep{amari1998natural,duan2020ngboost} to this correlated setting, boosting updates are determined by the Fisher information of the complete predictive distribution. Changes in covariate-dependent location and scale are therefore evaluated relative to the current kernel-induced covariance, allowing both components to account for overlapping sources of variation. By training the tree and kernel components against the same probabilistic objective, KDBoost allows measured covariates and relationships between observations to jointly shape both prediction and uncertainty.

KDBoost is most useful when domain representations, such as molecular fingerprints or gravitational waveforms, are readily available without bespoke feature engineering. A natural alternative is to concatenate them into boosted trees with post-hoc prediction intervals, which performs well under exchangeability. However, high-dimensional or non-Euclidean representations can crowd out informative covariates in tree splits, and post-hoc intervals rely on exchangeability rather than distance to reference data under spatial, chemical or physical-regime shift; we therefore test this alternative directly. The kernel component is also interpretable, allowing us to separate epistemic from aleatoric uncertainty and attributing predictions to specific reference observations. Beyond scalar regression, KDBoost extends to multivariate Gaussian and latent-Gaussian classification outcomes, with additive kernels combining multiple representations \citep{gonen2011multiple}. Across regional economic, macrocycle permeability, gravitational-wave and neural spike-train benchmarks, we ask when domain similarity adds value beyond covariates, when representations are complementary, and whether joint modelling improves point and probabilistic accuracy, robustness under distribution shift, and active learning.

\begin{figure*}[h!]
\centering
\includegraphics[width=\textwidth]{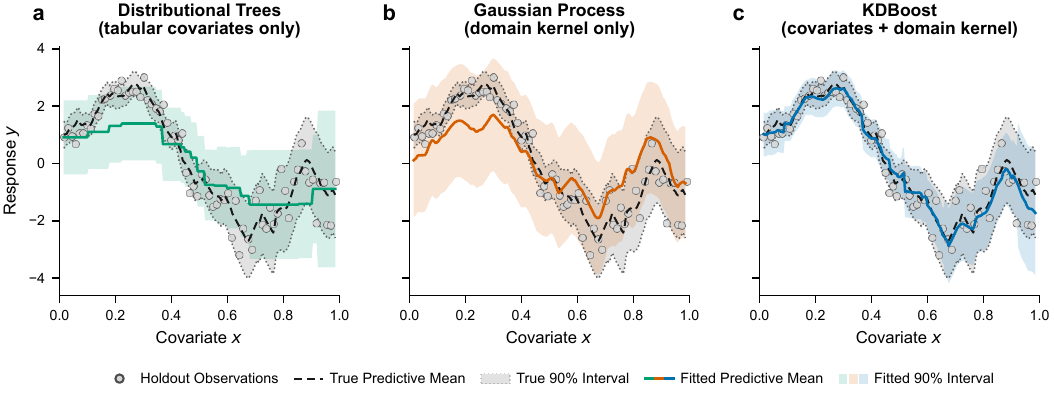}
\caption{\textbf{Isolating distributional tree and Gaussian process contributions in KDBoost.} Predictive distributions from \textbf{a}, distributional trees alone (without the kernel component), \textbf{b}, a Gaussian process alone (without boosted distributional trees) and \textbf{c}, full KDBoost, evaluated on the same held-out observations. Grey points show observations; the dashed black curve and grey shading indicate the true predictive mean and $90\%$ predictive interval, and coloured curves and shading show each model's fitted mean and $90\%$ interval. Ablating the kernel (\textbf{a}) recovers the nonlinear covariate trend but misses similarity-driven variation, whereas ablating the boosted trees (\textbf{b}) captures relational structure without flexible covariate-dependent mean and variance. Combining both components in KDBoost (\textbf{c}) closely recovers the true nonlinear, heteroscedastic and similarity-dependent predictive distribution.}
\label{fig:synthetic}
\end{figure*}

\section*{Results}

\subsection*{Joint Training Links Nonlinear Predictive Distributions and Structured Similarity Dependence}

KDBoost separates covariate-driven distributional effects from similarity-driven covariance effects using two complementary representations of each input observation. The covariate matrix $\mathbf{x}\in\mathbb{R}^{n\times p}$ (for $n$ observations and $p$ measured attributes) contains measured attributes that the boosted learners use directly, whereas a domain representation $\mathbf{s}$ defines relationships between observations through a predefined Gaussian-process kernel. 
High-dimensional representations such as molecular fingerprints, language-model embeddings or waveforms therefore need not be expanded into individual predictors. 
Instead, they enter through pairwise kernel evaluations and define a `covariance geometry' over the observations without enlarging the tabular predictor space. 
In principle, sufficiently informative engineered covariates could reproduce some of the same predictive structure, but KDBoost instead allows existing domain representations to be used directly, avoiding the need to first identify or reverse-engineer the features through which that structure should enter a boosting model. 
This distinction is particularly helpful when the domain representation is complementary to the measured covariates or encodes a qualitatively useful or intuitive notion of similarity.

For scalar regression, KDBoost learns a Gaussian-process from which the predictions are then inferred. 
After training,
\begin{equation}
    \mathbf{y}\mid\mathbf{x},\mathbf{s}
    \sim
    \mathcal{N}\!\left(
        \mathbf{F}_{\mu}(\mathbf{x}),
        \mathbf{K}_{\boldsymbol{\theta}}(\mathbf{s},\mathbf{s})
        +
        \operatorname{diag}
    \left\{
        \exp\!\left[\mathbf{F}_{\eta}(\mathbf{x})\right]
    \right\}
    \right).
    \label{eq:kdboost_gaussian}
\end{equation}
The learned boosted predictors $\mathbf{F}_{\mu}$ and $\mathbf{F}_{\eta}$ for the mean and covariate log-variance describe how the parameters of the response distribution vary with measured covariates, whereas the GP kernel $\mathbf{K}_{\boldsymbol{\theta}}$ captures residual variation shared between observations that are similar in $\mathbf{s}$; i.e.\ it is the covariance induced by the domain representation. The model therefore contains three interacting components of the predictive distribution: a nonlinear covariate-dependent mean, observation-specific residual variance (heteroscedasticity), and kernel-structured covariance between related observations. Importantly, these components are not fitted independently. A residual pattern can support several competing explanations (increased observation-specific variance or covariance shared between related observations) so changing one component changes the evidence available to the others.

KDBoost consequently estimates the distributional parameters and kernel covariance under a single joint likelihood. This changes the boosting procedure significantly. Under conditional independence, the likelihood factorises across observations and each sample contributes its own gradient and Fisher information. Kernel covariance removes this factorisation: the responses instead follow a correlated multivariate distribution, and both the gradient and Fisher information used to construct a tree update depend on the covariance structure of the complete training set. Extending the natural-gradient principle to this correlated setting, KDBoost evaluates updates using the Fisher information of the complete predictive distribution. Rather than averaging natural-gradient targets independently within each leaf, KDBoost estimates leaf values jointly under the correlated Fisher information matrix so that kernel-induced dependence between observations shapes every tree update (Methods). Changes in the covariate-dependent mean or log-variance are assessed in relation to the dependence already attributed to the kernel. Structured similarity dependence therefore supports the direction and magnitude of the distributional tree updates used to learn the model as well as the conditional prediction made after training.

\begin{figure*}[h!]
\centering
\includegraphics[width=\textwidth]{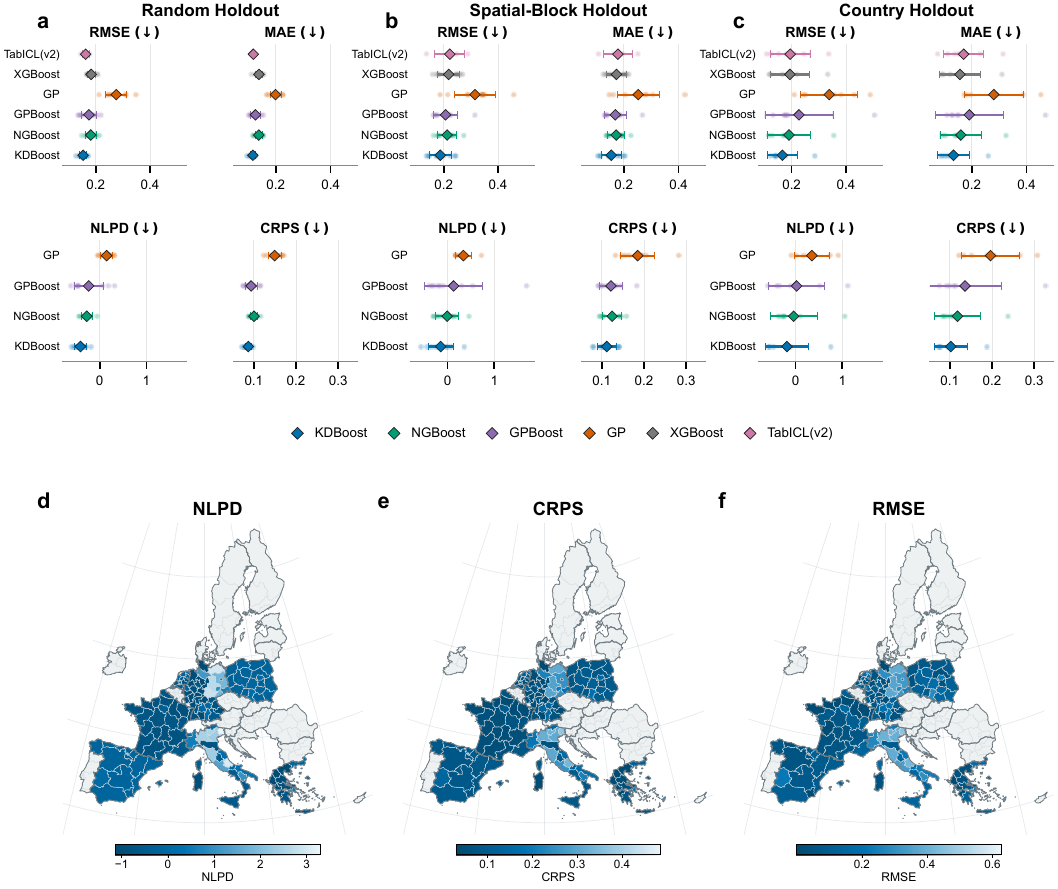}
\caption{\textbf{KDBoost provides accurate GDP prediction under increasingly demanding spatial distribution shifts.}
\textbf{a--c,} Predictive performance under random (\textbf{a}), spatial-block (\textbf{b}) and country (\textbf{c}) holdouts. RMSE and MAE are shown for KDBoost, NGBoost, GPBoost, GP, XGBoost and TabICL(v2), while NLPD and CRPS are shown for models providing predictive distributions. Light points represent individual splits; diamonds and horizontal bars denote the mean $\pm$ s.d. Lower values indicate better performance for all four metrics.
\textbf{d--f,} Spatial variation in KDBoost performance across NUTS-2 regions for NLPD (\textbf{d}), CRPS (\textbf{e}) and RMSE (\textbf{f}) under country holdout. Blue shading indicates performance in held-out test regions, with darker blue corresponding to lower metric values and therefore better predictive performance. Countries supplying the training data are shaded grey. Together, the panels summarise both aggregate predictive performance across holdout strategies and its geographic variation under country-level extrapolation.}
\label{fig:spatial}
\end{figure*}

Fisher information is relevant because the boosted distributional parameters and the Gaussian process need not lie on comparable scales: a change in a mean parameter and a change in a log-variance parameter can affect the predictive distribution very differently even when their raw magnitudes are similar. The Fisher information measures an update by its effect on the distribution rather than its Euclidean size, and in KDBoost it also reflects the current kernel-induced covariance between observations. In scalar regression, we optionally shrink the off-diagonal entries of the Fisher information matrix to control how strongly cross-observation coupling enters each tree update. At prediction time, a new observation's covariates determine its boosted distributional parameters, while its similarity to the training observations determines the contribution of the kernel component. Figure~\ref{fig:synthetic} illustrates the benefit of learning both sources of structure jointly: the distributional tree model captures the nonlinear covariate-dependent trend but misses residual variation encoded by the similarity representation, whereas the Gaussian process recovers relational structure but lacks flexibility in the covariate-dependent predictive distribution. KDBoost combines the two, so each component accounts for structure the other represents poorly and the predictive distribution follows the underlying response more closely. This separation also makes individual predictions interpretable in the applications below: each prediction splits into a covariate-driven boosted estimate plus explicit contributions from similar training observations, while predictive uncertainty separates into aleatoric and epistemic components. 

\subsection*{Structured Similarity Provides Information Beyond Nonlinear Covariate Effects}

A central premise of KDBoost is that scientifically meaningful similarity can remain predictive even after flexible nonlinear effects of measured covariates have been learned. In many scientific datasets, this information is carried by representations that play a different role from ordinary predictors: geographical position, molecular structure or waveform shape describes how observations are related, rather than simply adding another coordinate to the covariate vector. We therefore evaluated the two components of KDBoost from complementary directions. Comparison with NGBoost tests whether structured similarity dependence adds information beyond covariate-dependent distributional boosting \citep{duan2020ngboost}, whereas comparison with GPBoost tests whether flexible distributional learning adds value beyond a boosted mean model already coupled to Gaussian-process dependence \citep{sigrist2022gpboost}. Together, these comparisons separate the contribution of scientific similarity from the contribution of modelling the predictive distribution itself. We first considered regional economic prediction, where geographical location provides a simple and readily interpretable similarity measure. The task uses log gross domestic product (GDP) per capita across 242 European NUTS level~2 regions in the year 2000 \citep{eurostat_gdp_gpboost}. Each region is described by labour, capital, population and education, $\mathbf x=(L,K,\mathrm{pop},\mathrm{edu})$, together with geographical coordinates $\mathbf s=(\mathrm{longitude},\mathrm{latitude})$. Tabular models were trained on the measured economic covariates $\mathbf x$, while KDBoost and GPBoost additionally used geographical location to define the Gaussian-process covariance $\mathbf{K}_{\theta}(\mathbf{s},\mathbf{s})$. This construction separates nonlinear economic effects from spatial dependence between regions while allowing both to be estimated jointly. We report negative log predictive density (NLPD) and continuous ranked probability score (CRPS) as proper scoring rules for the full predictive distribution, together with root mean square error (RMSE) and mean absolute error (MAE) for point prediction. Across this and subsequent benchmarks, model hyperparameters (such as tree depth, boosting rounds, Fisher shrinkage and kernel update interval) were selected on training data only without using held-out splits (Methods; Supplementary Table~\ref{tab:supp_hyperparams}).

\begin{figure*}[t]
\centering
\includegraphics[width=\textwidth]{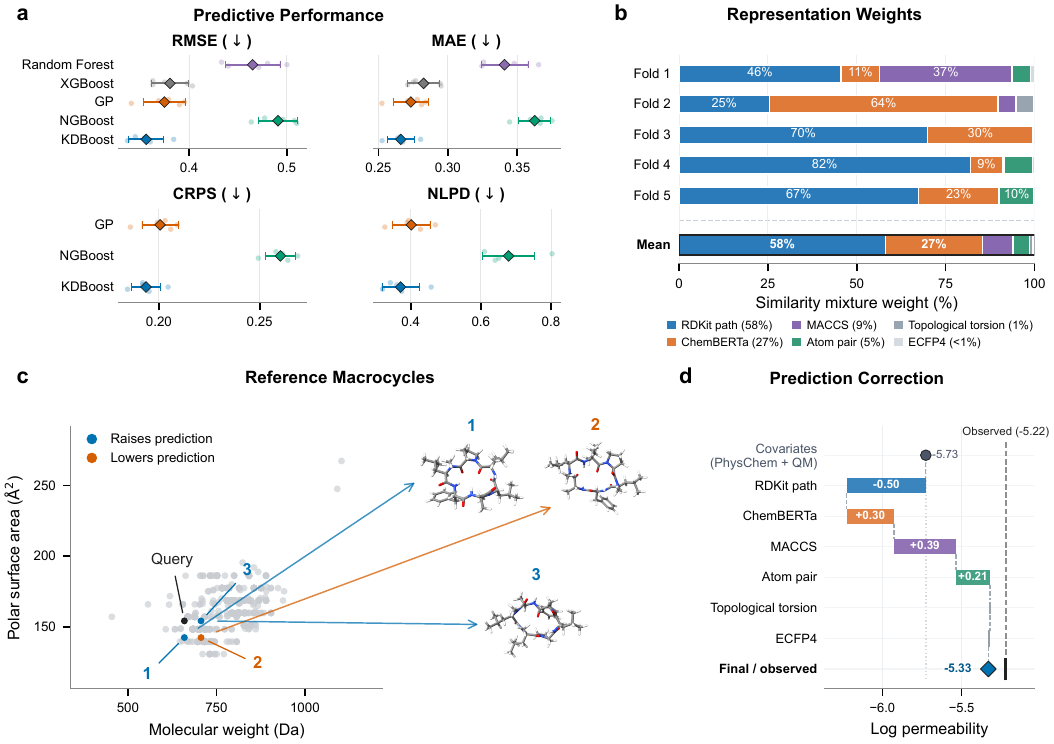}
\caption{\textbf{Multi-representation prediction and attribution of macrocycle permeability.}
\textbf{a}, Held-out predictive performance across models; light points show outer folds and diamonds with horizontal bars denote the mean $\pm$ s.d. Lower values indicate better performance.
\textbf{b}, Learned KDBoost similarity-mixture weights across folds and their mean, showing that although RDKit path and ChemBERTa carry the largest average weights, secondary representations receive substantial weight across individual folds and contribute jointly to the fitted kernel covariance.
\textbf{c}, Training macrocycles in molecular-weight and polar-surface-area space, with the held-out query in black and selected positive and negative reference contributors highlighted.
\textbf{d}, Representation-level kernel corrections (coloured as in \textbf{b}) applied to the physicochemical and quantum-mechanical (PhysChem + QM) covariate prediction for the query, illustrating how multiple complementary representations act together to move the prediction towards the observed value (blue diamond, final prediction; black tick, observed value).} \label{fig:macrocycles}
\end{figure*}

We evaluated the models under random, spatial-block and country holdouts (Fig.~\ref{fig:spatial}a--c; full numerical summaries for all benchmarks are given in Supplementary Table~\ref{tab:kdboost_benchmark_snapshot}), moving from interpolation among geographically interspersed regions to prediction under progressively stronger spatial and economic shift. Under random splitting, KDBoost achieved an RMSE of $0.154$, compared with $0.163$ for TabICL(v2), a recent open tabular foundation model whose CRPS is evaluated from predicted quantiles rather than a closed-form Gaussian density \citep{qu2026tabiclv2}. The gap widened under structured holdouts: KDBoost reduced RMSE from $0.222$ to $0.188$ under spatial blocking and from $0.195$ to $0.166$ under country holdout. It also achieved the lowest mean marginal NLPD in all three regimes while remaining among the strongest methods for CRPS and point prediction. Its NLPD advantage over NGBoost persisted from random splitting ($-0.411$ versus $-0.277$) through spatial-block ($-0.148$ versus $-0.010$) and country holdout ($-0.185$ versus $-0.042$). In a paired five-split comparison, concatenating coordinates into XGBoost with post-hoc Gaussian or split-conformal intervals edged out KDBoost under random splitting (RMSE $0.154$ versus $0.157$, NLPD $-0.436$ versus $-0.264$) but degraded and undercovered under spatial-block shift (90\% coverage errors of $-0.080$ and $-0.076$; RMSE $0.209$ versus $0.169$ for KDBoost; Supplementary Table~\ref{tab:supp_shift_stress}), highlighting that the kernel formulation is most valuable when exchangeability breaks. Geographical similarity therefore contributes predictive information beyond nonlinear covariate effects, most visibly in the quality of the full predictive distribution.

The comparison with GPBoost provides the complementary test. GPBoost already combines a boosted mean with Gaussian-process dependence, whereas KDBoost additionally learns covariate-dependent observation variance within the same correlated Fisher geometry \citep{sigrist2022gpboost}. GPBoost performed strongly when training and test regions were geographically interspersed, but the difference widened under structured holdouts. Under country holdout, its RMSE and CRPS were $0.227$ and $0.136$, compared with $0.166$ and $0.103$ for KDBoost. A Gaussian process based on spatial structure alone was weaker still. Across these comparisons, KDBoost gains from combining two sources of flexibility: nonlinear covariate-dependent mean and uncertainty, and structured similarity dependence induced by the spatial Gaussian-process component. The results therefore support the central joint-learning argument of the model rather than attributing the improvement to either component in isolation. The regional maps further show how this behaviour varies geographically (Fig.~\ref{fig:spatial}d--f). Under country holdout, NLPD, CRPS and RMSE remain low across many held-out regions but increase in localized areas where the available training regions provide weaker spatial support. 

Taken together, the GDP experiments show that even a simple distance measure, such as geographical proximity, can provide information for the learning process beyond flexible nonlinear modelling of labour, capital, population and education. The benefit becomes more pronounced and clearer as evaluation moves from random interpolation toward spatial and country-level shifts, while the probabilistic scores show that the gain extends beyond point accuracy to the predictive distribution itself. The complementary comparisons with NGBoost and GPBoost further show why both branches of the model matter: KDBoost combines covariate-dependent distributional learning with Gaussian-process dependence in a single correlated predictive model, allowing measured economic variables and geographical similarity to shape both prediction and uncertainty jointly.

\subsection*{Multiple Representations Capture Complementary Predictive Structure}

Scientific objects often admit several useful representations, each encoding a different notion of similarity. For molecules, these may describe local atomic environments, predefined structural motifs, atom pairs, molecular paths or features learned from large external chemical collections. Multiple-kernel and additive Gaussian-process models provide a natural way to combine such information by assigning separate covariance components to different representations \citep{gonen2011multiple}. KDBoost carries this principle into distributional boosting: each domain representation defines a kernel for the Gaussian-process component, while measured covariates remain inputs to the boosted distributional predictors and all components are estimated under the same likelihood. Rich molecular representations can be used directly through their pairwise similarities rather than concatenated into a single high-dimensional predictor matrix. For $M$ representations, we model the combined GP covariance as
\begin{equation}
    \mathbf{K}_{\mathrm{additive}}
    =
    \tau^2
    \sum_{m=1}^{M}
    w_m
    \mathbf{K}_{\theta_m}
    \!\left(
        \mathbf{s}^{(m)},\mathbf{s}^{(m)}
    \right),
    \label{eq:additive_kernel}
\end{equation}
where $\tau^2$ controls the overall magnitude of structured similarity dependence and $w_m \geq 0$ (with $\sum_{m=1}^{M} w_m = 1$) gives the normalised covariance weight assigned to representation $m$.

Macrocycle permeability provides a natural test of this capability. Cyclic peptides and related macrocycles are an increasingly important class of drug candidates, particularly for beyond-Rule-of-Five chemical space and targets such as intracellular protein--protein interactions that are difficult to address with conventional small molecules. Their broader use, however, is strongly constrained by membrane permeability, which remains a central challenge in cyclic-peptide design \citep{pei2019cellpenetration,liras2019permeability}. Permeation can depend on molecular conformation, intramolecular hydrogen bonding, polarity and environment-dependent structural changes, making it difficult to capture through a small number of physicochemical descriptors alone \citep{lexact2023permeability}. Experimental data are also comparatively limited and dispersed: CycPeptMPDB consolidated permeability measurements for 7,334 cyclic peptides from 45 publications and two pharmaceutical patents \citep{li2023cycpeptmpdb}. This combination of limited labelled data, conformational complexity and several plausible molecular representations makes macrocycle permeability a natural real-world setting for evaluating KDBoost.

We applied KDBoost to the CycPeptMPDB permeability data, using compounds with complete quantum and conformational descriptors and experimental permeability measurements \citep{li2023cycpeptmpdb}. The resulting analysis contained 2,917 macrocycles. The boosted component received eight quantum and conformational descriptors and ten physicochemical descriptors, while structured similarity dependence was defined by six complementary molecular representations: Morgan, MACCS, atom-pair, topological-torsion and RDKit-path fingerprints, and frozen ChemBERTa embeddings \citep{rogers2010ecfp,ahmad2022chemberta}. Binary fingerprints were compared with Tanimoto kernels and normalised ChemBERTa embeddings with a radial-basis-function kernel. Evaluation used five outer folds grouped by canonical molecular structure. Random Forest, XGBoost and NGBoost received the same measured covariates as the KDBoost trees, and we additionally compared against a six-kernel Gaussian process and against XGBoost and NGBoost with concatenated PCA representations. With at most 512 observations per final fit, KDBoost achieved an RMSE of $0.444$, CRPS of $0.234$ and NLPD of $0.547$, improving over both the six-kernel Gaussian process ($0.457$, $0.238$, $0.560$) and XGBoost with PCA representations ($0.452$, $0.243$, $0.631$); in the same concatenated-feature comparison, NGBoost with PCA representations was severely overconfident (NLPD $2.739$) (Fig.~\ref{fig:macrocycles}a). Cholesky reuse allowed training on all $\approx 2{,}465$ uncensored molecules per fold in about 76\,s and improved KDBoost to an RMSE of $0.356$, CRPS of $0.194$ and NLPD of $0.371$, compared with $0.375$, $0.201$ and $0.402$ for the full-data six-kernel Gaussian process and $0.380$, $0.208$ and $0.461$ for full-data XGBoost with PCA representations. Under a five-cluster ECFP4 chemical-space shift, KDBoost outperformed XGBoost with PCA representations and matched or modestly improved on the multi-kernel Gaussian process in RMSE, MAE and CRPS while remaining comparable in NLPD (Supplementary Table~\ref{tab:supp_shift_stress}). In sequential active learning from $n=40$ to $160$, selecting by conditional GP epistemic variance matched or modestly improved over total variance and outperformed random sampling (Supplementary Fig.~\ref{fig:supp_active_learning}). The gains were strongest in probabilistic prediction, showing that the combined similarity information contributes to the predictive distribution beyond what the measured covariates capture alone.

The fitted GP covariance learned a strongly non-uniform combination of the six molecular representations (Fig.~\ref{fig:macrocycles}b). RDKit path and ChemBERTa contributed the largest mean weights, at 58.1\% and 27.3\%, while MACCS, atom pair, topological torsion and ECFP4 contributed 8.6\%, 4.7\%, 1.0\% and 0.4\%, respectively. The balance between components changed across folds, with RDKit path ranging from 25.5\% to 82.0\% and ChemBERTa from 9.1\% to 64.2\%, showing that the most informative combination of molecular similarity depends on the compounds represented in the training data. Because the six molecular kernels are partially correlated, marginal-likelihood optimisation can also trade weight between overlapping representations across folds, so these weights reflect relative contributions within the fitted mixture rather than unique measures of causal importance. This is relevant because the six representations encode different aspects of molecular structure, from local substructures and atom-pair relationships to longer molecular paths and features learned from external chemical corpora. Importantly, the learned mixture did not simply reproduce the ranking of the individual Gaussian-process models. RDKit path, for example, contributed strongly within the joint covariance despite being less predictive on its own, indicating that its value emerges in combination with the other similarity measures. The additive GP component can retain representations that provide complementary structure even when they are not individually dominant, allowing KDBoost to learn a task-specific combination of molecular similarities rather than requiring a single representation to be selected in advance.

The same construction makes the similarity contribution to an individual prediction directly inspectable. For the illustrative held-out molecule CycPeptMPDB entry number 2864, the boosted covariate component predicted $-5.73$, while the GP component contributed a net similarity-based correction of $+0.40$, yielding a final prediction of $-5.33$ compared with the observed value of $-5.22$. Because permeability is reported on a logarithmic scale, less negative values correspond to higher permeability, so the similarity contribution shifts the prediction toward a more permeable molecule. Since the kernel components remain distinct, this correction can be decomposed by molecular representation and by individual training observation (Fig.~\ref{fig:macrocycles}c,d). The highlighted reference molecules have similar molecular weight and polar surface area yet contribute in opposite directions through the richer combination of molecular representations. KDBoost can exploit distinctions that are not apparent from familiar physicochemical descriptors while retaining a direct connection between the final predictive distribution and the previously measured molecules that inform it.

\subsection*{Alternative Response Models Extend to Multivariate and Categorical Predictions}

\begin{figure*}[h!]
\centering
\includegraphics[width=\textwidth]{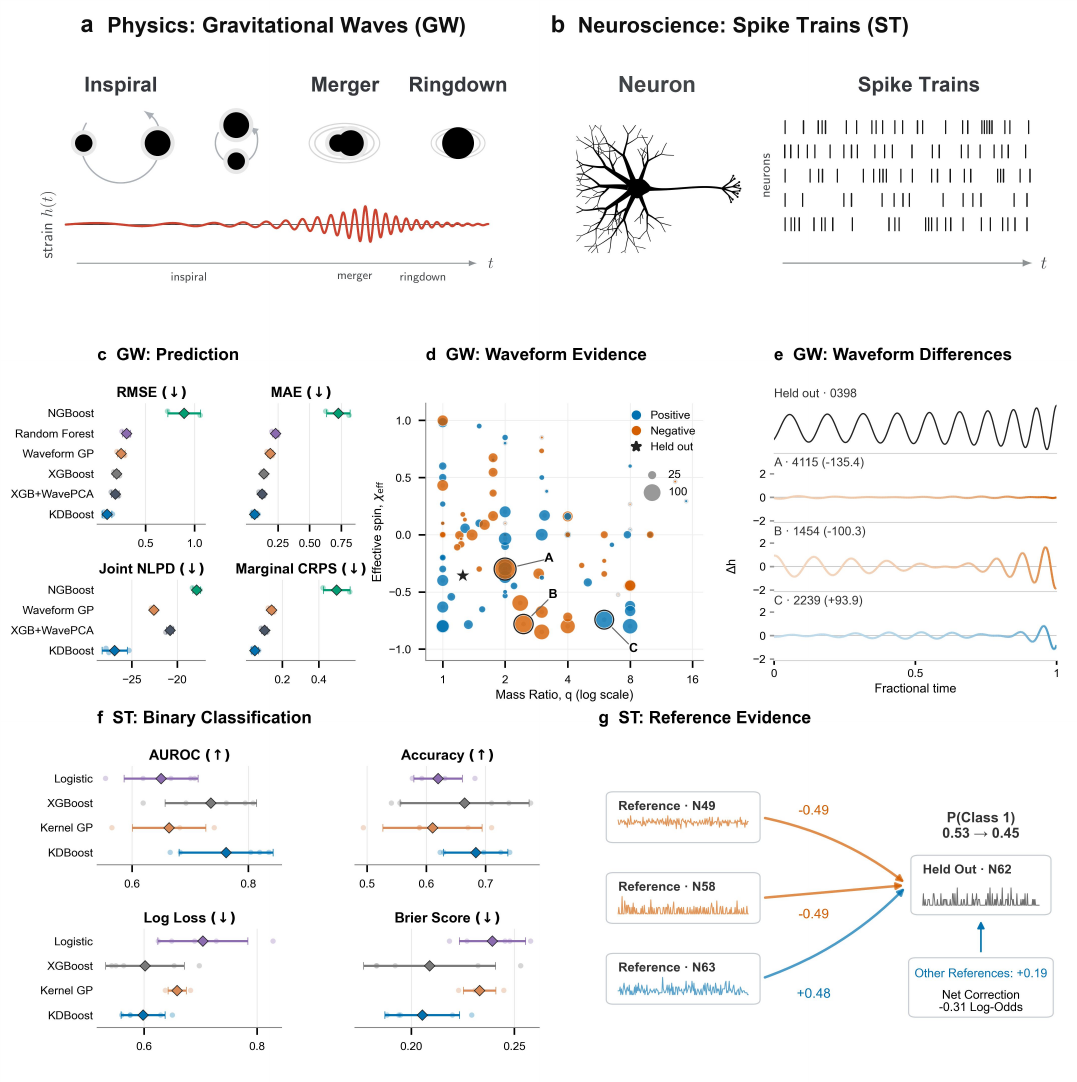}
\caption{\textbf{Multivariate regression and classification with domain kernels.}
\textbf{a,b}, Representative gravitational waveforms and salamander retinal spike trains used to define domain similarity.
\textbf{c}, Multivariate prediction of six merger outcomes across three random holdouts, comparing KDBoost against tabular baselines, a multi-output waveform GP and XGBoost with concatenated waveform PCA features (XGB+WavePCA). RMSE, MAE and marginal CRPS are standardised by each target's training-set standard deviation and averaged across outputs; joint NLPD is reported per system.
\textbf{d}, Signed reference-system contributions to the GP correction of final-spin prediction for held-out system SXS:BBH:0398. Blue contributions increase the prediction, orange contributions decrease it, and point size denotes contribution magnitude.
\textbf{e}, Held-out and reference waveform differences after phase alignment, with colour intensity indicating sensitivity of the fitted reference contribution to local waveform masking.
\textbf{f}, Binary spike-train classification across five neuron-group-disjoint folds. Higher AUROC and accuracy and lower log loss and Brier score indicate better performance. In \textbf{c,f}, light points show individual splits and diamonds with horizontal bars denote the mean $\pm$ s.d.
\textbf{g}, Signed contributions from three reference spike windows to one held-out prediction, expressed in latent log-odds. Blue arrows indicate positive contributions and orange arrows negative contributions, with arrow width encoding absolute magnitude; traces show binned spike counts and N identifiers denote recording neuron groups.}\label{fig:gw_neural}
\end{figure*}

The joint-learning principle of KDBoost is not restricted to scalar Gaussian responses. Domain representations define structured similarity through the GP component, while the response model determines how this information enters the predictive distribution. This separation allows the same framework to extend naturally to multivariate and categorical outcomes without changing the role of the domain representation. We examined these extensions using simulated binary black-hole mergers and retinal spike-train classification (Fig.~\ref{fig:gw_neural}). Binary black-hole mergers provide a particularly natural multivariate example because a single dynamical event produces several physically coupled quantities. In the strong-field regime around merger, numerical-relativity simulations jointly describe the evolving gravitational waveform and the properties of the final black hole \citep{centrella2010blackholes,boyle2019sxs}. We predicted six outcomes (peak waveform amplitude and angular frequency, ringdown angular frequency and amplitude-decay rate, and remnant mass and spin) using compact binary-system properties in the boosted component and pre-merger waveform segments to define structured similarity through a local-trajectory kernel. The response model represented all six quantities jointly, with covariance across outputs in both the GP and residual components.

Across three random holdouts, multivariate KDBoost achieved a mean standardised RMSE of $0.105$ and MAE of $0.066$, compared with $0.202$ and $0.139$ for multivariate XGBoost, $0.305$ and $0.230$ for multivariate Random Forest, and $0.894$ and $0.727$ for multivariate NGBoost (Fig.~\ref{fig:gw_neural}c). It also achieved a joint NLPD of $-26.90$ and a mean standardised marginal CRPS of $0.050$, compared with $-17.86$ and $0.498$ for multivariate NGBoost. Two stronger baselines isolate the contribution of each component: a multi-output waveform Gaussian process without trees (RMSE $0.250$, CRPS $0.141$, joint NLPD $-22.59$), and XGBoost with concatenated phase-invariant waveform PCA features and post-hoc out-of-fold residual covariance (RMSE $0.190$, CRPS $0.103$, joint NLPD $-20.81$). Under physical-regime extrapolation, holding out the top and bottom 20\% of binary regimes, the post-hoc XGBoost baseline degraded more sharply than KDBoost (RMSE $1.114$ versus $0.600$, joint NLPD $157.3$ versus $36.1$), with 90\% empirical coverage dropping to $39.6\%$ compared with $66.3\%$ for KDBoost (Supplementary Table~\ref{tab:supp_shift_stress}); remaining undercoverage reflects that tree predictors extrapolate as constants outside the training covariate range, so distance awareness arises solely from the kernel component. Both the boosted mean and the waveform kernel therefore contribute, and the pre-merger waveform carries predictive structure beyond the compact tabular description of the binary system that can be incorporated directly into a joint predictive distribution. The same Gaussian process component also connects individual predictions to previously simulated systems. For held-out system SXS:BBH:0398, the boosted covariate component predicted a remnant spin of $0.901$, while waveform-defined similarity contributed a correction of $-0.360$, giving a final prediction of $0.541$ against an observed value of $0.584$. This correction can be decomposed into signed contributions from individual training systems and related to familiar physical coordinates such as mass ratio and effective spin (Fig.~\ref{fig:gw_neural}d). The corresponding reference waveforms can be inspected directly, and local masking identifies the waveform regions to which the fitted reference contribution is most sensitive (Fig.~\ref{fig:gw_neural}e), linking the estimate to specific simulated mergers and to the parts of their pre-merger dynamics that drive the correction.

Categorical outcomes require a different likelihood but retain the same separation between measured covariates and structured similarity. For binary responses, KDBoost combines boosted covariate-dependent logits with a kernel-defined latent Gaussian component, and predictive probabilities are obtained by Fisher--Laplace inference. We evaluated this construction on retinal spike-train classification, where the temporal organisation of spikes carries biologically meaningful information about the neural response \citep{berry1997retinal,prentice2016retina,lazarevich2023spikebench}. Observations from the same recording group were kept together in five neuron-group-disjoint folds. The boosted component received compact spike-train summaries, while an event-time kernel compared temporal spike patterns directly. In binary classification, KDBoost achieved a mean AUROC of $0.762$, accuracy of $0.684$, log loss of $0.598$ and Brier score of $0.205$, the strongest values on all four metrics relative to logistic regression, XGBoost and the kernel Gaussian process classifier (Fig.~\ref{fig:gw_neural}f). The advantage extended to four-way classification, where native softmax Fisher--Laplace inference with coupled per-class trees and Laplace predictive-variance marginalisation gave a log loss of $1.189$, Brier score of $0.641$, AUROC of $0.735$ and accuracy of $0.502$, outperforming XGBoost ($1.216$, $0.655$, $0.725$ and $0.481$), logistic regression and the kernel Gaussian process on all four metrics (Supplementary Fig.~\ref{fig:supp_neural_fourway}). Structured spike-train similarity therefore remains useful for probabilistic classification when combined with nonlinear covariate effects.

Together, these experiments show that the KDBoost construction extends naturally across substantially different response models while preserving the same joint-learning principle. In the gravitational-wave setting, structured similarity between pre-merger waveforms contributes to a multivariate predictive distribution over several physically coupled outcomes, while the GP component remains traceable to specific simulated reference systems and informative regions of the waveform. In the neural setting, the same separation between measured covariates and structured similarity carries over to probabilistic classification through a latent Gaussian component, allowing temporal spike-train structure to contribute directly to class probabilities. Across both applications, the domain representation remains in its natural form rather than being reduced entirely to engineered predictors, and the response model can be adapted to the structure of the scientific outcome without changing how similarity enters the model. KDBoost therefore provides a common probabilistic framework for scalar, multivariate and categorical prediction in which nonlinear covariate effects, structured similarity dependence and predictive uncertainty are learned jointly, while retaining a direct connection between individual predictions and the scientifically meaningful observations that inform them.

\section*{Conclusions}

Scientific datasets often contain more structure than can be represented by a compact table of measured covariates. Molecules, waveforms, spatial coordinates and spike trains provide not only information about individual observations, but also scientifically meaningful ways to compare them. KDBoost is designed for this setting. It combines flexible nonlinear modelling of measured covariates with structured similarity dependence defined through kernel-based Gaussian-process components, allowing both sources to contribute to a common predictive distribution. This is particularly relevant for small and medium scientific datasets, where observations are limited, domain-specific representations are often available, and extensive feature engineering may be difficult to justify. The central methodological advance is to bring together two complementary developments in probabilistic boosting: covariate-dependent predictive distributions and Gaussian-process dependence between related observations. KDBoost trains these components under the same likelihood and uses the Fisher information of the complete correlated predictive distribution to update the boosted parameters. Nonlinear mean effects, heterogeneous uncertainty and structured similarity dependence are therefore learned jointly. The same construction accommodates several domain representations through additive GP covariance components, allowing fingerprints, learned embeddings or other similarity measures to contribute simultaneously while remaining distinct within the fitted model. KDBoost thus brings distributional boosting, Gaussian-process dependence and additive kernel modelling into a single probabilistic learning procedure.

Across regional economic prediction, macrocycle permeability, gravitational-wave modelling and neural spike-train classification, the framework performed strongly for point and probabilistic prediction while illustrating different roles for structured similarity. Geographical coordinates added information beyond nonlinear economic covariates; multiple molecular representations contributed complementary information to permeability prediction; pre-merger waveforms informed multivariate prediction of related merger outcomes; and temporal spike-train similarity remained useful for binary and four-way probabilities. These applications also show that domain representations can be incorporated in their natural form rather than first being converted into bespoke engineered predictors. A further advantage is that the GP component remains connected to identifiable training observations at prediction time. In the molecular and gravitational-wave applications, similarity-based corrections could be traced to specific reference observations and, where several kernels were used, to the representations through which they contributed. This creates a direct link between the predictive distribution and concrete molecules or simulated systems that can be inspected alongside domain knowledge. These decompositions describe the fitted model rather than causal mechanisms, but they provide a practical way to understand which previous observations inform a prediction and its uncertainty.

Several extensions follow directly from the joint distributional and Gaussian-process construction. The boosted response model could be extended beyond Gaussian location and scale to heavier-tailed, censored or mixture likelihoods, allowing additional distributional parameters to vary with covariates while structured similarity remains in the GP component. The multivariate formulation could move beyond separable covariance to learn representation-specific dependence across outputs, distinguishing similarity shared across readouts from similarity specific to individual conditions. Scalability is already practical in the exact setting, since Cholesky reuse trains dense KDBoost on $n \approx 2{,}500$ observations in about one minute, while Nystr\"om--Woodbury approximations offer a prospective route to scaling beyond $n > 10^4$ in future work. The prediction-level decomposition also points towards prospective experimental design, in which predictive uncertainty, kernel-specific similarity, and reference-observation influence guide the next measurement, as our macrocycle active-learning experiment demonstrates by separating epistemic from aleatoric variance. KDBoost ultimately provides a common model for two sources of information that scientists routinely encounter: what has been measured about an observation and how it relates to examples already studied. By learning nonlinear predictive distributions and structured similarity dependence together, the method lets both shape prediction and uncertainty without requiring either to be engineered into the form of the other. The resulting model is flexible across response types, accommodates multiple domain representations and preserves a direct connection to the reference observations behind individual predictions. This offers a practical foundation for probabilistic learning from scientific datasets in which every measured example is valuable and similarity itself carries information.

\section*{Methods}

\subsection*{KDBoost overview}

KDBoost combines nonlinear covariate-dependent boosted distribution learners with additional dependence defined through domain representations by using Gaussian processes. Gradient boosting constructs additive predictors through successively training base learners that minimise a loss function \cite{friedman2001greedy}.
Distributional boosting then applies this principle to predict multiple parameters defining a probability distribution \cite{duan2020ngboost}. 
KDBoost couples these predictors to a Gaussian-process (GP) \cite{rasmussen2006gaussian} covariance defined over the domain representations. Importantly, it estimates both the GP hyperparameters and the boosted distributional predictors together under a common loss function. The input data consists of $n$ measured covariates $\mathbf{x}_i$, responses $y_i$ and $M$ (allowed to be one) domain representations $\mathbf{s}_i=\left(\mathbf{s}_i^{(1)}, \dots, \mathbf{s}_i^{(M)}\right)$. 
The covariates are used to train the boosted distributional predictors whilst the domain representations are used in the GP through user-specified kernels.
In KDBoost, for scalar regression, we model that the response vector $\mathbf{y}$ is normally distributed as
\begin{equation}\label{eq:model}
    \mathbf{y} \mid \mathbf{x},  \mathbf{s} \sim \mathcal N(\boldsymbol{\mu},\boldsymbol{\Sigma}), 
    \quad \boldsymbol{\Sigma} = \mathbf{K}_{\theta}+\mathbf{D},
    \quad \mathbf{D} = \operatorname{diag}\!\left(\exp[\boldsymbol{\eta}]\right).
\end{equation}
Here the GP kernel $\mathbf{K}_{\theta}$, contributing to the off-diagonal cross-covariances, only depends on the domain representations $\mathbf{s}$ whilst $\boldsymbol{\mu}$ and $\boldsymbol{\eta}$ only depend on the covariates $\mathbf{x}$.
The parameters to estimate are then $\boldsymbol{\mu}$, $\boldsymbol{\eta}$ (as functions of $\mathbf{x}$) and the hyperparameters $\theta$ of the GP kernel.
We use boosted predictors to predict the covariate-dependent mean $\boldsymbol{\mu}$ and log variance $\boldsymbol{\eta}$ and use a GP to infer additional representation-dependent mean and variance from the kernel $\mathbf{K}_\theta$. Algorithm~\ref{alg:kdboost} outlines the general boosting procedure, with each component detailed in the sections below.
\begin{algorithm}[h]
\caption{Kernel-Distributional Boosting (KDBoost)}
\label{alg:kdboost}
\footnotesize
\begin{algorithmic}[1]
\Require Covariates $\mathbf{x}\in\mathbb{R}^{n\times p}$, domain representations $\mathbf{s}$, responses $\mathbf{y}\in\mathbb{R}^n$, kernel family $k_{\theta}$, boosting rounds $T$, learning rates $(\nu_\mu,\nu_\eta)$, kernel update interval $k$.
\State Initialise predictors $F_{\mu}^{(0)}(\mathbf{x})$, $F_{\eta}^{(0)}(\mathbf{x})$, and kernel hyperparameters $\theta^{(0)}$ \Comment{optionally warm-start $\theta^{(0)}$}
\For{$t = 1, \dots, T$}
    \State Form covariance $\boldsymbol{\Sigma} = \mathbf{K}_{\theta^{(t-1)}}(\mathbf{s},\mathbf{s}) + \operatorname{diag}\!\left(\exp\!\left[F_{\eta}^{(t-1)}(\mathbf{x})\right]\right)$
    \For{$u \in \{\mu, \eta\}$}
        \State Compute $\nabla_{u}\mathcal{L}$ and Fisher information matrix
        \State Fit base learner $h_u^{(t)}(\mathbf{x})$ along the natural gradient direction
        \State Select step size $\rho_u \le \nu_u$ by line search to decrease $\mathcal{L}$ in Eq.~\eqref{eq:likelihood}
        \State Update $F_{u}^{(t)} \gets F_{u}^{(t-1)} + \rho_u\, h_u^{(t)}$ \Comment{refresh $\boldsymbol{\Sigma}$ after updating $\eta$}
    \EndFor
    \If{$t \bmod k = 0$}
        \State Update $\theta^{(t)} \gets \arg\min_{\theta}\,\mathcal{L}\!\left(F_{\mu}^{(t)}, F_{\eta}^{(t)}, \theta; \mathbf{y}\right)$ via constrained optimisation
    \Else
        \State $\theta^{(t)} \gets \theta^{(t-1)}$
    \EndIf
\EndFor
\State \textbf{Prediction at $(\mathbf{x}_*, \mathbf{s}_*)$:} substitute $F_{\mu}^{(T)}$ and $F_{\eta}^{(T)}$ into Eq.~\eqref{eq:model} and condition the GP with $\mathbf{K}_{\theta^{(T)}}$ to obtain $\mathcal{N}(\mu_*, \sigma_*^2)$ in Eq.~\eqref{eq:prediction_dist}.
\end{algorithmic}
\end{algorithm}

\subsection*{Representations and Choosing the Kernel}

Domain representations enter KDBoost through positive semidefinite kernels that define covariance between observations.
There can be different types of domain representations, e.g.\ binary fingerprints, continuous embeddings, spatial coordinates and time-dependent signals, which can be used simultaneously. 
In the situation where multiple representations are available each individual representation can use different kernel families according to their structure. 
These multiple representations are combined through an additive kernel, following the approach often used in multiple-kernel learning and additive GP models \cite{gonen2011multiple,lu2022additive}. For $M$ representations, we write
\begin{equation}
    \theta=(\theta_1,\dots,\theta_M, w_1,\dots, w_M, \tau)
\end{equation}
and
\begin{equation}
    \mathbf{K}_{\theta}
    =
    \tau^2
    \sum_{m=1}^{M}
    w_m
    \mathbf{K}_{\theta_m},
    \quad
    w_m\geq 0,
    \quad
    \sum_{m=1}^{M}w_m=1,
\end{equation}
where, for each domain representation $\mathbf{s}^{(m)}$, the kernel
\begin{equation}
    [\mathbf{K}_{\theta_m}]_{ij}
    =
    k_{\theta_m}
    \left(\mathbf{s}^{(m)}_i,\mathbf{s}^{(m)}_j\right)
\end{equation}
can be chosen independently.
The $\theta_m$ are the hyperparameters for the kernel $\mathbf{K}_{\theta_m}$ chosen for representation $m$, whilst the weight $w_m$ describes the normalised share of the kernel allocated to representation $m$; finally, $\tau$ is an overall scale that governs the influence of the GP in KDBoost.

Thus each representation contributes a separate kernel component with an associated non-negative covariance weight, while an overall scale controls the magnitude of structured similarity variation.
During boosting, base learners are fitted using the current kernel hyperparameters $\theta$, which are re-estimated periodically (every $k$ rounds) by minimising the negative log marginal likelihood in Eq.~\eqref{eq:likelihood} under bounded constraints while holding the boosted predictors fixed.
The weights quantify the relative contribution of each representation to the combined GP covariance, following the general interpretation used in multiple-kernel and additive GP models \cite{gonen2011multiple,lu2022additive}. Because each individual domain representation retains its own kernel, the model adapts their relative importance to the data. 

\subsection*{Likelihood and Information Geometry}
With $\mathbf{r}=\mathbf{y}-\boldsymbol{\mu}$, we can write the negative log likelihood of our ansatz as
\begin{equation}\label{eq:likelihood}
    \mathcal{L}(q,\theta,\mathbf{y})
    =
    \frac{1}{2}\mathbf{r}^{\mathsf T}
    \boldsymbol{\Sigma}^{-1}\mathbf{r}
    +
    \frac{1}{2}\log|\boldsymbol{\Sigma}|
    +
    \frac{n}{2}\log(2\pi),
\end{equation}
where $q=(\boldsymbol{\mu},\boldsymbol{\eta})$ denotes the covariate-dependent parameters. 
Distributional boosting happens at constant $\theta$ and follows the natural-gradient principle \cite{amari1998natural,duan2020ngboost}, meaning that we boost in the direction of the natural-gradient
\begin{equation}\label{eq:nat-grad}
    \nabla_{q, \mathrm{nat}} \mathcal{L}(q,\theta,\mathbf{y})
    =
    \mathbf{I}^{-1}(q) \nabla_q \mathcal{L}(q,\theta,\mathbf{y}),
\end{equation}
defined as the ordinary gradient multiplied by the inverse of the Fisher information matrix $\mathbf{I}(q)$. As $\boldsymbol{\Sigma}$ includes the domain representations through the GP kernel, the natural-gradient reflects both the distributional parameters being updated and the current covariance structure between observations. The Fisher information matrix
\begin{equation}
    \mathbf{I}(q)
    =
    \mathbb{E}_{\mathbf{y}\sim\mathcal{N}(\boldsymbol{\mu},\boldsymbol{\Sigma})} \left[
        \nabla_q\mathcal{L}\,
        \nabla_q\mathcal{L}^{\mathsf T}
    \right]
\end{equation}
can be arranged as
\begin{equation}
\begin{bmatrix}
\mathbf{I}_{\mu\mu} & \mathbf{I}_{\mu\eta} \\
\mathbf{I}_{\eta\mu} & \mathbf{I}_{\eta\eta}
\end{bmatrix}.
\label{eq:fisher-partitioned}
\end{equation}
As all centred odd moments of a Gaussian distribution are zero, it follows that $\mathbf{I}_{\mu\eta}=0$. Furthermore, letting $\mathbf{P}=\boldsymbol{\Sigma}^{-1}$, $\boldsymbol{\alpha}=\mathbf{P}\mathbf{r}$ and writing $\nabla_q \mathcal{L} = (\nabla_{\boldsymbol{\mu}} \mathcal{L}, \nabla_{\boldsymbol{\eta}} \mathcal{L})$, it immediately follows that
\begin{align}
    &\nabla_{\boldsymbol{\mu}} \mathcal{L}
    =
    -\boldsymbol{\alpha},
    \quad
    &&\mathbf{I}_{\mu\mu}
    =
    \mathbf{P},\label{eq:nab_I_mu}\\
    &\nabla_{\boldsymbol{\eta}} \mathcal{L}
    =
    \frac{1}{2}\mathbf{D}
    \left[
        \operatorname{diag}(\mathbf{P})
        -
        \boldsymbol{\alpha}\odot\boldsymbol{\alpha}
    \right],
    \quad
    &&\mathbf{I}_{\eta\eta}
    =
    \frac{1}{2}
    \mathbf{D}
    (\mathbf{P}\odot\mathbf{P})
    \mathbf{D},\label{eq:nab_I_eta}
\end{align}
where $\odot$ denotes element-wise multiplication and $\operatorname{diag}(\mathbf{P})$ denotes the vector of diagonal entries. 
Since $\mathbf{P} = (\mathbf{K}_\theta + \mathbf{D})^{-1}$, both Fisher blocks incorporate the current structured similarity dependence between observations.
Together, the gradients and Fisher blocks define the local geometry of the complete correlated predictive distribution. 
KDBoost carries this geometry into the boosting step by fitting each learner update against the natural-gradient rather than simply the gradient, the observation-wise derivatives, alone.

\subsection*{Learning the parameters}

KDBoost is trained by alternating between natural-gradient boosting updates of $F_\mu(\mathbf{x})$ and $F_\eta(\mathbf{x})$ at fixed $\theta$ and periodic re-optimisation of $\theta$ by minimising Eq.~\eqref{eq:likelihood} subject to the constraints.
Because $\mathbf{I}_{\mu\eta}=0$ in Eq.~\eqref{eq:fisher-partitioned}, the mean and log-variance blocks decouple in Eq.~\eqref{eq:nat-grad}, yielding $\nabla_{u,\mathrm{nat}}\mathcal{L}=\mathbf{I}_{uu}^{-1}\nabla_u\mathcal{L}$ for $u\in\{\mu,\eta\}$. Both blocks $\mathbf{I}_{uu}$ are $n\times n$ matrices over the observations whose off-diagonal entries arise from the domain kernel $\mathbf{K}_\theta$. To control how strongly these off-diagonal entries enter the boosting updates without altering the GP covariance or Eq.~\eqref{eq:likelihood}, we define the shrunk Fisher information matrix block
\begin{equation}\label{eq:shrunk_fisher}
    \mathbf{M}_{\alpha_u}
    =
    \alpha_u \mathbf{I}_{uu} + (1 - \alpha_u)\operatorname{Diag}(\mathbf{I}_{uu}),
    \qquad 0 \le \alpha_u \le 1,
\end{equation}
where $\operatorname{Diag}(\mathbf{I}_{uu})$ denotes the $n\times n$ diagonal matrix keeping only the diagonal entries of $\mathbf{I}_{uu}$. Setting $\alpha_u = 1$ retains the full correlated block $\mathbf{I}_{uu}$, whereas $\alpha_u = 0$ keeps only its diagonal entries and removes the off-diagonal terms from the boosting step; intermediate values interpolate continuously between the two. In our experiments, tuned scalar GDP regression used $\alpha_\mu = 0.5$ and $\alpha_\eta = 0.1$, scalar macrocycle regression used $\alpha_\mu = 1.0$ (with $\alpha_\eta = 0.25$ for heteroscedastic scale updates), and multivariate gravitational-wave regression, neural classification and all paired leaf-refitting ablations used the unshrunk block $\alpha_u = 1$ (Supplementary Tables~\ref{tab:supp_leaf_ablation} and~\ref{tab:supp_hyperparams}). At each boosting round, a base learner $h_u(\mathbf{x})$ is fitted along the natural-gradient direction defined by $\mathbf{M}_{\alpha_u}$, scaled by a step size $\rho_u \le \nu_u$ chosen by backtracking line search to decrease Eq.~\eqref{eq:likelihood}. Kernel hyperparameters $\theta$ are optionally warm-started before boosting and re-optimised every $k$ rounds via bounded L-BFGS-B minimisation of Eq.~\eqref{eq:likelihood} subject to the constraints using analytical gradients.

\subsection*{Coupled Leaf Updates in Regression Trees}

In our current implementation, the base learners are regression trees. For a parameter block $u\in\{\mu,\eta\}$ with gradient $\mathbf{g} = \nabla_u\mathcal{L}$ and Fisher block $\mathbf{M} = \mathbf{M}_{\alpha_u}$, KDBoost proposes a tree partition by fitting one or more regression trees on the covariates $\mathbf{x}$ to the natural-gradient targets. Standard tree leaf averages treat observations as independent and therefore ignore the off-diagonal entries of $\mathbf{M}$. Instead, we determine all leaf values jointly under $\mathbf{M}$. For a partition with $L$ leaves and indicator matrix $\mathbf{Z}\in\{0,1\}^{n\times L}$, the leaf vector $\boldsymbol{\beta}\in\mathbb{R}^L$ minimises the regularised quadratic model
\begin{equation}
    Q(\boldsymbol{\beta})
    =
    \mathbf{g}^{\mathsf T}\mathbf{Z}\boldsymbol{\beta}
    +
    \frac{1}{2}
    \boldsymbol{\beta}^{\mathsf T}
    \mathbf{Z}^{\mathsf T}\mathbf{M}\mathbf{Z}
    \boldsymbol{\beta}
    +
    \frac{\lambda}{2}
    \|\boldsymbol{\beta}\|_2^2,
\end{equation}
yielding the coupled base learner
\begin{equation}
    h_u(\mathbf{x}) = \mathbf{Z}\boldsymbol{\beta}^{*},\quad
     \boldsymbol{\beta}^{*}
    =
    -\left(\mathbf{Z}^{\mathsf T}\mathbf{M}\mathbf{Z} + \lambda\,\mathrm{Id}_L\right)^{-1}
    \mathbf{Z}^{\mathsf T}\mathbf{g},
\end{equation}
where $\lambda \ge 0$ is a leaf ridge penalty and $\mathrm{Id}_L$ is the $L\times L$ identity matrix. Unlike standard tree boosting, $\mathbf{Z}^{\mathsf T}\mathbf{M}\mathbf{Z}$ is generally non-diagonal, so the leaf values are solved jointly rather than leaf by leaf. In particular, although the unconstrained mean natural-gradient simplifies to $\mathbf{I}_{\mu\mu}^{-1}\nabla_{\boldsymbol{\mu}}\mathcal{L} = -\mathbf{r}$, projecting onto the $L$-leaf subspace via $\mathbf{Z}$ prevents $\mathbf{P} = \boldsymbol{\Sigma}^{-1}$ from cancelling, so $\boldsymbol{\beta}^*$ still depends on the domain kernel. The main computational cost per boosting round is the $O(n^3)$ Cholesky factorisation of $\boldsymbol{\Sigma}$ required to evaluate the gradients, the Fisher information matrix, and line-search steps of Eq.~\eqref{eq:likelihood}. Because $\boldsymbol{\Sigma}$ does not depend on $\boldsymbol{\mu}$, this factorisation is reused across leaf solves and line-search evaluations during $\boldsymbol{\mu}$ updates, as well as across boosting rounds whenever $\boldsymbol{\eta}$ and $\theta$ remain fixed.

\subsection*{Prediction and Interpretation}

To infer at a new point $(\mathbf{x}_*,\mathbf{s}_*)$, the boosted predictors determine the covariate-dependent distributional parameters while the domain kernel specifies covariance with the training data. Prediction therefore combines the learned functions $F_\mu(\mathbf{x}_*)$ and $F_\eta(\mathbf{x}_*)$ evaluated at $\mathbf{x}_*$ with conditional contributions inferred from the GP \cite{rasmussen2006gaussian}. Let $\mathbf{k}_{*} = k_{\theta}(\mathbf{s},\mathbf{s}_{*})\in\mathbb{R}^n$ and $k_{**} = k_{\theta}(\mathbf{s}_{*},\mathbf{s}_{*})$; the joint distribution of the training responses $\mathbf{y}$ and the new response $y_*$ is
\begin{equation}
\begin{bmatrix}
\mathbf{y}\\
{y}_*
\end{bmatrix}
\sim
\mathcal{N}\!\left(
\begin{bmatrix}
F_\mu(\mathbf{x})\\
F_\mu(\mathbf{x}_*)
\end{bmatrix},
\begin{bmatrix}
 \boldsymbol{\Sigma} & \mathbf{k}_{*}\\
\mathbf{k}_{*}^{\mathsf T} & k_{**}+\exp[F_{\eta}(\mathbf{x}_*)]
\end{bmatrix}
\right).
\end{equation}
Conditioning on the observed training responses $\mathbf{y}$ gives the predictive distribution
\begin{equation}\label{eq:prediction_dist}
{y}_* \mid \mathbf{y}
\sim
\mathcal{N}(\mu_*,\sigma_*^2),
\end{equation}
where
\begin{align}
\mu_* &=
\underbrace{F_\mu(\mathbf{x}_*)}_{\text{boosted predictor}}
+
\underbrace{
\mathbf{k}_{*}^{\mathsf T}\boldsymbol{\alpha}
}_{\text{GP contribution}}, \label{eq:pred_mean}\\
\sigma_*^2 &=
\underbrace{
\exp[F_{\eta}(\mathbf{x}_{*})]
}_{\text{aleatoric}}
+
\underbrace{
k_{**} - \mathbf{k}_{*}^{\mathsf T} \boldsymbol{\Sigma}^{-1}\mathbf{k}_{*}
}_{\text{epistemic}}. \label{eq:pred_var}
\end{align}
Both the predictive mean and variance therefore split into two parts: a boosted term determined by the new observation's covariates $\mathbf{x}_*$, and a GP term determined by its kernel similarity to the training data. Note that the epistemic term in Eq.~\eqref{eq:pred_var} represents conditional GP epistemic variance at fixed fitted trees and kernel hyperparameters, and does not include uncertainty in tree structure or hyperparameter estimation. The GP mean contribution can be written as a sum of signed contributions from the training data. 
With additive kernels, these contributions can additionally be separated by representation, allowing the relational part of an individual prediction to be inspected at both the training and representation levels. 
Specifically,
\begin{equation}
    {\mu}_{*}
    -
    F_{\mu}(\mathbf{x}_{*})
    =
    \sum_{i=1}^{n}c_{*i},
    \qquad
    c_{*i}
    =
    k_{\theta}(\mathbf{s}_{*},\mathbf{s}_i)\alpha_i.
\end{equation}
and, further, for additive kernels,
\begin{equation}
    c_{*i}
    =
    \sum_{m=1}^{M}c_{*i}^{(m)},
    \qquad
    c_{*i}^{(m)}
    =
    \tau^2w_m
    k_{\theta_m}
    \left(\mathbf{s}_{*}^{(m)},\mathbf{s}_{i}^{(m)}\right)
    \alpha_i.
\end{equation}
Summing over training observations gives the contribution of representation $m$:
\begin{equation}
    \Delta_{*}^{(m)}
    =
    \sum_{i=1}^{n}c_{*i}^{(m)}.
\end{equation}
All contributions are expressed in the units of the modelled response. 
Positive and negative terms indicate training data that shift the GP contribution upward or downward relative to the boosted learned predictions.
The resulting terms therefore provide an additive decomposition of the fitted GP correction and can be inspected at the level of individual training observations. 
Predictive intervals are obtained from the corresponding conditional predictive distribution \eqref{eq:prediction_dist}.

\subsection*{Multivariate and Categorical Responses}

KDBoost extends to multivariate continuous responses by combining the observation-level kernel with covariance across response dimensions, following standard constructions for multi-output Gaussian processes and vector-valued kernels \cite{alvarez2012kernels}. For $d$ coupled continuous outcomes, let $\mathbf{Y}\in\mathbb{R}^{n\times d}$ denote the response matrix and $\mathbf{F}_\mu(\mathbf{x})\in\mathbb{R}^{n\times d}$ the matrix of boosted covariate mean predictors (one ensemble per output). Pairing the domain kernel $\mathbf{K}_\theta\in\mathbb{R}^{n\times n}$ with a $d\times d$ output-covariance matrix $\mathbf{B}$ for the GP component and a $d\times d$ residual covariance matrix $\mathbf{R}$ shared across observations gives
\begin{equation}
    \operatorname{vec}(\mathbf{Y}) \mid \mathbf{x}, \mathbf{s}
    \sim
    \mathcal{N}\!\left(
        \operatorname{vec}(\boldsymbol{\mu}),\,
        \boldsymbol{\Sigma}
    \right),
    \quad
    \boldsymbol{\Sigma}
    =
    \mathbf{K}_{\theta}\otimes\mathbf{B}
    +
    \mathrm{Id}_{n}\otimes\mathbf{R},
\end{equation}
where $\operatorname{vec}(\cdot)$ stacks the rows of a matrix observation by observation and $\otimes$ is the Kronecker product. Because $\mathbf{R}$ is shared across observations, boosting only updates the mean predictors $\mathbf{F}_\mu(\mathbf{x})$. In each round, a regression tree is proposed for each output and all $d$ sets of leaf values are estimated jointly under the same coupled quadratic objective as in the scalar case, with Fisher information $\mathbf{I}_{\mu\mu} = \boldsymbol{\Sigma}^{-1}$. The kernel parameters $\theta$ and output covariances $\mathbf{B}$ and $\mathbf{R}$ are re-estimated periodically by minimising the joint negative log likelihood.

For classification with $C$ classes ($C=2$ binary, $C>2$ multiclass), the response follows a (generalised) Bernoulli distribution instead of a Gaussian one. We model $C-1$ unconstrained logits (log-odds) per observation, fixing one reference class at zero, and mapping the logits to class probabilities through a logistic ($C=2$) or softmax ($C>2$) transformation. Let $\boldsymbol{\ell}\in\mathbb{R}^{n\times(C-1)}$ denote the logit matrix. We model $\boldsymbol{\ell}$ with a latent GP, 
\begin{equation}
    \boldsymbol{\ell} = \mathbf{F}(\mathbf{x}) + \mathbf{f}
\end{equation}
where $\mathbf{F}(\mathbf{x}) \in\mathbb{R}^{n\times(C -1)}$ is an ensemble of boosted covariate predictors (one ensemble per non-reference class) and $\operatorname{vec}(\mathbf{f}) \sim \mathcal{N}\!\left(\mathbf{0},\,\mathbf{K}_{\theta}\otimes\mathrm{Id}_{C-1} \right)$.
As the marginal likelihood (integrating out $\mathbf{f}$) has no closed-form analytical solution, we approximate the posterior of $\mathbf{f}$ by a Gaussian via a Laplace approximation \cite{rasmussen2006gaussian,sigrist2022lagaboost}, yielding approximate marginal likelihood and marginal Fisher information. These quantities then enter the same coupled tree-boosting update as in the Gaussian case, with one tree per non-reference class. For a new input $(\mathbf{x}_*, \mathbf{s}_*)$, conditioning on this approximate posterior gives a Gaussian predictive distribution over the logits, which is mapped to class probabilities by Monte Carlo averaging through the logistic or softmax transformation.

\subsection*{Experimental Datasets and Representations}

\paragraph{Synthetic data.}
Synthetic experiments combine known nonlinear covariate effects, a simulated relational component and heterogeneous observation variance. The generating model provides known predictive means and intervals against which the fitted models can be compared.

\paragraph{Regional economic output.}
The regional economic benchmark uses GDP per capita for European NUTS-2 regions, originally obtained from Eurostat and distributed as a prepared dataset through the GPBoost repository \cite{eurostat_gdp_gpboost}. We use the year-2000 observations and model log GDP per capita. Regional socioeconomic variables enter the boosted component, while geographical coordinates define the spatial covariance. Random, spatial-block and country holdouts are used to evaluate prediction under progressively stronger spatial distribution shifts.

\paragraph{Macrocycle permeability.}
Macrocycle structures and log-scale membrane permeability measurements are obtained from CycPeptMPDB \cite{li2023cycpeptmpdb}. Starting from 3,258 cyclic peptides with complete quantum-chemical conformational ensemble descriptors, we restrict the exact-response benchmark to the 2,917 compounds with exact, uncensored permeability measurements (excluding left-censored measurements at the $-10$ assay floor, unknown-limit zero entries and unquantified records). The boosted component receives 18 covariates: eight quantum-chemical conformational ensemble descriptors (total conformer count, unique conformer count, lowest-conformer energy, Boltzmann population of the lowest-energy conformer, ensemble temperature, Boltzmann-weighted ensemble energy, conformational ensemble entropy and ensemble free energy) together with ten RDKit physicochemical descriptors \cite{rdkit} (molecular weight, Crippen $\log P$, topological polar surface area, hydrogen-bond donor and acceptor counts, rotatable bond count, ring count, heavy-atom count, fraction of $sp^3$ carbons and molar refractivity). Missing covariate values are median-imputed and standardised using training-fold statistics only.

The kernel component combines six complementary molecular representations: five binary fingerprints generated with RDKit \cite{rdkit} (Morgan ECFP4 (2,048 bits) \cite{rogers2010ecfp}, MACCS keys (167 bits), atom-pair, topological-torsion and RDKit-path fingerprints) together with frozen 384-dimensional embeddings extracted by mean-pooling the last hidden layer of the ChemBERTa-77M-MLM checkpoint \cite{ahmad2022chemberta,chemberta77mcheckpoint} over non-padding, non-special tokens without truncation. Binary fingerprints $\mathbf{f}_i, \mathbf{f}_j$ are compared via Tanimoto similarity,
\begin{equation}
    k_{\mathrm{Tan}}(\mathbf{f}_i,\mathbf{f}_j)
    =
    \frac{\mathbf{f}_i^{\mathsf T}\mathbf{f}_j}
    {\|\mathbf{f}_i\|_2^2+\|\mathbf{f}_j\|_2^2
      -\mathbf{f}_i^{\mathsf T}\mathbf{f}_j},
\end{equation}
and unit-normalised ChemBERTa embeddings $\widetilde{\mathbf{e}}_i$ via a radial-basis-function kernel,
\begin{equation}
    k_{\mathrm{emb}}(i,j)
    =
    \exp\left[
        -\frac{
            \|\widetilde{\mathbf{e}}_i-\widetilde{\mathbf{e}}_j\|_2^2
        }{2\ell^2}
    \right].
\end{equation}
Evaluation uses five outer folds grouped by canonical molecular structure so identical structures never cross folds (without imposing scaffold-disjoint evaluation); we report both the capped small-data regime ($n \le 512$ training molecules per fold) and the full uncensored dataset ($n \approx 2{,}465$ training molecules per fold), and additionally evaluate chemical-cluster shift via five-fold $k$-means clustering on ECFP4 fingerprints.

\paragraph{Gravitational waves.}
The gravitational-wave benchmark uses simulated binary black-hole mergers from the Simulating eXtreme Spacetimes catalogue \cite{boyle2019sxs}. Tabular binary-system parameters enter the boosted predictors, while pre-merger waveform segments define the relational representation. The multivariate response contains six waveform and remnant quantities, evaluated using common training and test partitions. The six responses are peak waveform amplitude, peak angular frequency, ringdown angular frequency, logarithmic amplitude decay rate, final remnant mass and final remnant spin. The local trajectory representation is held fixed across the independent and joint KDBoost comparisons. The reported random-holdout comparison uses three common splits.

\paragraph{Neuronal spike trains.}
The neuronal experiments use retinal classification tasks distributed through SpikeBench \cite{lazarevich2023spikebench}, based on recordings of salamander retinal ganglion-cell populations \cite{prentice2016retina}. Compact spike-train summaries enter the boosted component, while temporal firing patterns define an event-time kernel. Binary and four-class responses are evaluated using grouped folds that keep observations from the same recording group together. Each spike-train window is represented by counts $c_{ib}$ in the 200 stored temporal bins, with bin positions $t_b$. The event-time overlap is
\begin{equation}
    A_{ij}
    =
    \sum_{b=1}^{T}\sum_{d=1}^{T}
    c_{ib}c_{jd}
    \exp\left(-\frac{|t_b-t_d|}{\tau}\right),
    \qquad T=200.
\end{equation}
This construction accounts for spike multiplicities and assigns greater overlap to events occurring close in time. For non-empty windows, we normalise the overlap as
\begin{equation}
    G_{ij}
    =
    \frac{A_{ij}}{\sqrt{A_{ii}A_{jj}}},
\end{equation}
and define the final kernel by
\begin{equation}
    k_{\mathrm{event}}(i,j)
    =
    \exp\left(-\frac{1-G_{ij}}{\ell^2}\right).
\end{equation}
Here, $\tau$ controls temporal tolerance in bin units and $\ell$ controls the transformation from normalised overlap to covariance. Kernel settings are selected within the training procedure. Binary and four-class evaluation uses five grouped folds.

\subsection*{Model Selection, Baselines, and Evaluation}

All preprocessing operations are fitted using training data only. Model settings are selected using the designated validation procedure for each experiment, and test observations are excluded from model fitting and selection. Comparators include Random Forest \cite{breiman2001random}, XGBoost \cite{chen2016xgboost}, NGBoost \cite{duan2020ngboost}, Gaussian processes \cite{rasmussen2006gaussian} and, for the spatial benchmark, GPBoost \cite{sigrist2022gpboost}. The information supplied to each comparator follows the design of the corresponding experiment. Tree-based baselines use measured covariates, whereas GP baselines use the specified domain representation or kernel. Regression performance is summarised using root mean squared error (RMSE), mean absolute error (MAE), negative log predictive density (NLPD) and continuous ranked probability score (CRPS). NLPD and CRPS are proper scoring rules and evaluate the full predictive distribution \cite{gneiting2007scoring}. Classification performance is assessed using area under the receiver operating characteristic curve, accuracy, logarithmic loss and Brier score, with logarithmic loss and Brier score evaluating probabilistic predictions \cite{gneiting2007scoring}. For scalar responses,
\begin{align}
    \mathrm{RMSE}
    &=
    \sqrt{
        \frac{1}{n_{\mathrm{test}}}
        \sum_i(y_i-\widehat{\mu}_i)^2
    },
    \\
    \mathrm{MAE}
    &=
    \frac{1}{n_{\mathrm{test}}}
    \sum_i|y_i-\widehat{\mu}_i|,
    \\
    \mathrm{NLPD}
    &=
    -\frac{1}{n_{\mathrm{test}}}
    \sum_i\log p_i(y_i),
    \\
    \mathrm{CRPS}
    &=
    \frac{1}{n_{\mathrm{test}}}
    \sum_i
    \int_{-\infty}^{\infty}
    \left[
        H_i(z)-\mathbb{1}(y_i\leq z)
    \right]^2
    \,\mathrm{d}z,
\end{align}
where $p_i$ and $H_i$ are the predictive density and cumulative distribution function for test observation $i$. For Gaussian predictions with standard deviation $s_i$, CRPS is evaluated analytically:
\begin{equation}
    \mathrm{CRPS}_i
    =
    s_i
    \left[
        z_i\{2\Phi(z_i)-1\}
        +
        2\phi(z_i)
        -
        \frac{1}{\sqrt{\pi}}
    \right],
    \quad
    z_i=\frac{y_i-\widehat{\mu}_i}{s_i},
\end{equation}
where $\Phi$ and $\phi$ denote the standard normal distribution and density. For gravitational-wave responses, RMSE, MAE and marginal CRPS are computed after scaling each output by its training-set standard deviation and are then averaged over the six outputs. Joint NLPD evaluates the multivariate predictive density of all six responses for each held-out system in the original response units. It therefore assesses dependence between outputs as well as their marginal predictions. It is averaged across held-out systems, rather than evaluating a joint density across the entire test set. For multiclass predictions $\pi_{ic}$, logarithmic loss and Brier score are
\begin{align}
    \mathrm{LogLoss}
    &=
    -\frac{1}{n_{\mathrm{test}}}
    \sum_i\log\pi_{i,y_i},
    \\
    \mathrm{Brier}
    &=
    \frac{1}{n_{\mathrm{test}}}
    \sum_i\sum_{c=1}^{C}
    \left[
        \pi_{ic}-\mathbb{1}(y_i=c)
    \right]^2.
\end{align}
Binary Brier score uses the squared error of the positive-class probability. Four-class Brier score sums squared errors across classes. Multiclass AUROC is the macro-average of one-versus-rest AUROC values, and accuracy uses the class with the largest predicted probability. Standard point-prediction Random Forest and XGBoost baselines are evaluated using point-prediction metrics only, whereas models supplying native predictive distributions are evaluated using their corresponding predictive densities; for the concatenated-representation stress tests (XGBoost + PCA and XGBoost + WavePCA), post-hoc Gaussian predictive distributions are formed from out-of-fold training residuals for probabilistic comparison. Metrics are computed separately for each held-out split and summarised by their mean and standard deviation across splits. The standard deviation describes variation between evaluation splits and is not a confidence interval for the mean.

\section*{Data Availability}
All benchmark datasets are publicly available from their original sources (Eurostat/GPBoost, CycPeptMPDB, SXS and SpikeBench), and preprocessing scripts for reproducing the exact benchmark inputs are available at \url{https://github.com/DSDD-UCPH/KDBoost}.

\section*{Code Availability}
All code required to reproduce the analyses and figures in this study, including the KDBoost implementation and environment specifications, is available at \url{https://github.com/DSDD-UCPH/KDBoost} (with a permanent Zenodo archive to be deposited upon publication).

\section*{Acknowledgements}
J.V.\ acknowledges support from the Lundbeck Foundation under Grant No.~R483-2024-1621, as well as access to the Google Antigravity for Science program.
\section*{Competing Interests}
A.J.K.\ is a co-founder and CTO of Synamics Therapeutics and an employee and warrant holder of Kvantify. The remaining authors declare no competing interests.

\bibliographystyle{unsrt}
\bibliography{references}


\clearpage
\setcounter{table}{0}
\setcounter{figure}{0}
\renewcommand{\thetable}{S\arabic{table}}
\renewcommand{\thefigure}{S\arabic{figure}}

\onecolumn
\section*{Supplementary Information}

\begin{table}[h!]
\centering
\caption{
\textbf{Predictive performance for the experiments presented in the paper,
including supplementary four-way spike-train classification.}
Values are mean $\pm$ s.d.\ across evaluation splits.
For macrocycle permeability, Multi-Kernel GP combines all six molecular representations,
XGBoost + PCA concatenates measured covariates with PCA projections of the six representations
using out-of-fold residual variance for probabilistic scores, and full-$n$ rows use all
$\approx 2{,}465$ uncensored training molecules per fold.
For gravitational waves, RMSE, MAE and marginal CRPS are standardised by each target's
training-set standard deviation and averaged across six outputs; joint NLPD is reported per
system in the original response units. Waveform GP uses the pre-merger waveform kernel with
learned output covariances and no trees, while XGBoost + WavePCA concatenates phase-invariant
waveform PCA features with covariates and uses post-hoc out-of-fold residual covariance.
Probabilistic regression scores are otherwise reported only for models supplying native
predictive distributions. TabICL(v2) CRPS is computed from its native predictive quantiles,
and NLPD is omitted because no normalised predictive density is supplied.
For classification, log loss and Brier score are reported under their own names; four-way
KDBoost uses native softmax Fisher--Laplace inference; four-way AUROC is the macro-average
of one-versus-rest AUROC, and four-way Brier score sums squared errors across classes.
Lower values are better for NLPD, CRPS, RMSE, MAE, log loss and Brier score;
higher values are better for AUROC and accuracy.
90\% CE is signed empirical coverage minus 0.90, and SD is the mean predictive standard
deviation. Dashes denote metrics unavailable from the models. Boldface indicates the best
result within each comparison group.
}
\label{tab:kdboost_benchmark_snapshot}

\scriptsize
\setlength{\tabcolsep}{5pt}
\renewcommand{\arraystretch}{1.10}

\begin{tabular*}{\textwidth}{@{\extracolsep{\fill}}llrrrrrr@{}}
\toprule
\multicolumn{8}{l}{%
  \cellcolor{black!7}\textbf{a.\ European regional GDP}
} \\[-0.2em]
\midrule
\textbf{Case} & \textbf{Model} &
\textbf{NLPD ($\downarrow$)} & \textbf{CRPS ($\downarrow$)} &
\textbf{RMSE ($\downarrow$)} & \textbf{MAE ($\downarrow$)} &
\textbf{90\% CE} & \textbf{SD} \\
\midrule

Random & XGBoost
& -- & --
& $0.183\pm0.014$ & $0.139\pm0.013$
& -- & -- \\

& TabICL(v2)
& -- & $\mathbf{0.085\pm0.004}$
& $0.163\pm0.012$ & $0.118\pm0.004$
& $-0.018\pm0.034$ & -- \\

& NGBoost
& $-0.277\pm0.112$ & $0.100\pm0.009$
& $0.182\pm0.019$ & $0.138\pm0.013$
& $-0.014\pm0.088$ & $0.183\pm0.029$ \\

& GP
& $0.148\pm0.123$ & $0.149\pm0.015$
& $0.276\pm0.039$ & $0.199\pm0.019$
& $0.018\pm0.046$ & $0.287\pm0.015$ \\

& GPBoost
& $-0.236\pm0.316$ & $0.094\pm0.015$
& $0.175\pm0.028$ & $0.126\pm0.018$
& $-0.059\pm0.054$ & $0.136\pm0.018$ \\

& \textbf{KDBoost}
& $\mathbf{-0.411\pm0.128}$ & $0.087\pm0.008$
& $\mathbf{0.154\pm0.014}$ & $\mathbf{0.117\pm0.010}$
& $0.033\pm0.044$ & $0.185\pm0.050$ \\

\addlinespace[0.4em]

Spatial block & XGBoost
& -- & --
& $0.218\pm0.041$ & $0.174\pm0.036$
& -- & -- \\

& TabICL(v2)
& -- & $0.132\pm0.037$
& $0.222\pm0.056$ & $0.179\pm0.051$
& $-0.120\pm0.145$ & -- \\

& NGBoost
& $-0.010\pm0.248$ & $0.125\pm0.022$
& $0.213\pm0.035$ & $0.173\pm0.031$
& $-0.035\pm0.086$ & $0.220\pm0.062$ \\

& GP
& $0.337\pm0.165$ & $0.185\pm0.041$
& $0.315\pm0.076$ & $0.253\pm0.077$
& $-0.006\pm0.067$ & $0.344\pm0.061$ \\

& GPBoost
& $0.128\pm0.623$ & $0.122\pm0.028$
& $0.207\pm0.044$ & $0.170\pm0.041$
& $-0.088\pm0.163$ & $0.187\pm0.066$ \\

& \textbf{KDBoost}
& $\mathbf{-0.148\pm0.270}$ & $\mathbf{0.112\pm0.023}$
& $\mathbf{0.188\pm0.039}$ & $\mathbf{0.155\pm0.036}$
& $0.020\pm0.117$ & $0.229\pm0.075$ \\

\addlinespace[0.4em]

Country & XGBoost
& -- & --
& $0.194\pm0.072$ & $0.157\pm0.073$
& -- & -- \\

& TabICL(v2)
& -- & $0.122\pm0.050$
& $0.195\pm0.073$ & $0.171\pm0.073$
& $-0.116\pm0.208$ & -- \\

& NGBoost
& $-0.042\pm0.505$ & $0.118\pm0.054$
& $0.190\pm0.078$ & $0.160\pm0.076$
& $-0.054\pm0.217$ & $0.206\pm0.051$ \\

& GP
& $0.348\pm0.368$ & $0.196\pm0.069$
& $0.339\pm0.105$ & $0.281\pm0.107$
& $-0.027\pm0.131$ & $0.319\pm0.038$ \\

& GPBoost
& $0.021\pm0.597$ & $0.136\pm0.086$
& $0.227\pm0.125$ & $0.191\pm0.125$
& $-0.170\pm0.179$ & $0.171\pm0.073$ \\

& \textbf{KDBoost}
& $\mathbf{-0.185\pm0.456}$ & $\mathbf{0.103\pm0.040}$
& $\mathbf{0.166\pm0.056}$ & $\mathbf{0.134\pm0.059}$
& $-0.019\pm0.161$ & $0.208\pm0.076$ \\

\bottomrule
\end{tabular*}

\vspace{0.7em}

\begin{tabular*}{\textwidth}{@{\extracolsep{\fill}}llrrrrrr@{}}
\toprule
\multicolumn{8}{l}{%
  \cellcolor{black!7}\textbf{b.\ Macrocycle permeability}
} \\[-0.2em]
\midrule
\textbf{Case} & \textbf{Model} &
\textbf{NLPD ($\downarrow$)} & \textbf{CRPS ($\downarrow$)} &
\textbf{RMSE ($\downarrow$)} & \textbf{MAE ($\downarrow$)} &
\textbf{90\% CE} & \textbf{SD} \\
\midrule

Five folds, $n\le 512$ & Random Forest
& -- & --
& $0.465\pm0.028$ & $0.341\pm0.017$
& -- & -- \\

& XGBoost
& -- & --
& $0.468\pm0.024$ & $0.345\pm0.016$
& -- & -- \\

& XGBoost + PCA
& $0.631\pm0.071$ & $0.243\pm0.014$
& $0.452\pm0.033$ & $0.329\pm0.020$
& $0.009\pm0.023$ & -- \\

& Multi-Kernel GP
& $0.560\pm0.102$ & $0.238\pm0.019$
& $0.457\pm0.044$ & $0.327\pm0.024$
& $-0.009\pm0.028$ & $0.401\pm0.013$ \\

& NGBoost
& $0.679\pm0.075$ & $0.260\pm0.007$
& $0.491\pm0.020$ & $0.362\pm0.011$
& $-0.005\pm0.035$ & $0.432\pm0.049$ \\

& \textbf{KDBoost}
& $\mathbf{0.547\pm0.085}$ & $\mathbf{0.234\pm0.018}$
& $\mathbf{0.444\pm0.044}$ & $\mathbf{0.319\pm0.024}$
& $0.014\pm0.019$ & $0.425\pm0.013$ \\

\addlinespace[0.4em]

Five folds, full $n$ & XGBoost + PCA
& $0.461\pm0.042$ & $0.208\pm0.007$
& $0.380\pm0.019$ & $0.283\pm0.011$
& $0.025\pm0.011$ & -- \\

& Multi-Kernel GP
& $0.402\pm0.053$ & $0.201\pm0.009$
& $0.375\pm0.022$ & $0.273\pm0.013$
& $0.018\pm0.011$ & $0.381\pm0.004$ \\

& \textbf{KDBoost}
& $\mathbf{0.371\pm0.053}$ & $\mathbf{0.194\pm0.007}$
& $\mathbf{0.356\pm0.018}$ & $\mathbf{0.266\pm0.010}$
& $0.011\pm0.010$ & $0.360\pm0.004$ \\

\bottomrule
\end{tabular*}

\vspace{0.7em}

\begin{tabular*}{\textwidth}{@{\extracolsep{\fill}}llrrrr@{}}
\toprule
\multicolumn{6}{l}{%
  \cellcolor{black!7}\textbf{c.\ Gravitational-wave regression}
} \\[-0.2em]
\midrule
\textbf{Case} & \textbf{Model} &
\textbf{Joint NLPD ($\downarrow$)} &
\textbf{Marginal CRPS ($\downarrow$)} &
\textbf{Joint RMSE ($\downarrow$)} &
\textbf{Joint MAE ($\downarrow$)} \\
\midrule

Random & Multivariate NGBoost
& $-17.861\pm0.426$ & $0.498\pm0.073$
& $0.894\pm0.167$ & $0.727\pm0.093$ \\

& Multivariate Random Forest
& -- & --
& $0.305\pm0.040$ & $0.230\pm0.025$ \\

& Waveform GP
& $-22.585\pm0.224$ & $0.141\pm0.015$
& $0.250\pm0.040$ & $0.189\pm0.022$ \\

& Multivariate XGBoost
& -- & --
& $0.202\pm0.030$ & $0.139\pm0.014$ \\

& XGBoost + WavePCA
& $-20.806\pm0.384$ & $0.103\pm0.016$
& $0.190\pm0.038$ & $0.126\pm0.022$ \\

& \textbf{Multivariate KDBoost}
& $\mathbf{-26.904\pm1.381}$ & $\mathbf{0.050\pm0.019}$
& $\mathbf{0.105\pm0.049}$ & $\mathbf{0.066\pm0.025}$ \\

\bottomrule
\end{tabular*}

\vspace{0.7em}

\begin{tabular*}{\textwidth}{@{\extracolsep{\fill}}llrrrr@{}}
\toprule
\multicolumn{6}{l}{%
  \cellcolor{black!7}\textbf{d.\ Neural spike data}
} \\[-0.2em]
\midrule
\textbf{Case} & \textbf{Model} &
\textbf{Log Loss ($\downarrow$)} &
\textbf{Brier ($\downarrow$)} &
\textbf{AUROC ($\uparrow$)} &
\textbf{Accuracy ($\uparrow$)} \\
\midrule

Binary & Log.\ Reg.
& $0.704\pm0.080$ & $0.239\pm0.016$
& $0.650\pm0.064$ & $0.620\pm0.041$ \\

& XGBoost
& $0.602\pm0.070$ & $0.209\pm0.032$
& $0.735\pm0.079$ & $0.665\pm0.109$ \\

& Kernel GP
& $0.659\pm0.016$ & $0.233\pm0.008$
& $0.663\pm0.063$ & $0.610\pm0.084$ \\

& \textbf{KDBoost}
& $\mathbf{0.598\pm0.039}$ & $\mathbf{0.205\pm0.018}$
& $\mathbf{0.762\pm0.081}$ & $\mathbf{0.684\pm0.054}$ \\

\addlinespace[0.4em]

Four-way & Log.\ Reg.
& $1.285\pm0.074$ & $0.688\pm0.029$
& $0.694\pm0.035$ & $0.441\pm0.052$ \\

& XGBoost
& $1.216\pm0.064$ & $0.655\pm0.031$
& $0.725\pm0.028$ & $0.481\pm0.045$ \\

& Kernel GP
& $1.357\pm0.018$ & $0.735\pm0.010$
& $0.590\pm0.035$ & $0.333\pm0.033$ \\

& \textbf{KDBoost}
& $\mathbf{1.189\pm0.063}$ & $\mathbf{0.641\pm0.035}$
& $\mathbf{0.735\pm0.041}$ & $\mathbf{0.502\pm0.065}$ \\

\bottomrule
\end{tabular*}

\end{table}

\begin{table}[h!]
\centering
\caption{\textbf{Coupled Fisher leaf-refitting ablation.} Mean paired differences (coupled leaf refitting minus ordinary natural-gradient leaf averages) under the unshrunk Fisher information matrix ($\alpha_u = 1$), zero leaf ridge ($\lambda = 0$) and natural-target CART proposals across held-out splits. Negative values indicate improvement for RMSE, CRPS, NLPD, log loss and Brier score; positive values indicate improvement for AUROC and accuracy. Regression scores use training-standardised targets; gravitational-wave joint NLPD is reported per six-output system.}
\label{tab:supp_leaf_ablation}
\scriptsize
\setlength{\tabcolsep}{6pt}
\renewcommand{\arraystretch}{1.15}

\begin{tabular*}{\textwidth}{@{\extracolsep{\fill}}llrrrr@{}}
\toprule
\multicolumn{6}{l}{\cellcolor{black!7}\textbf{a.\ Regression tasks (refitted minus ordinary)}} \\[-0.2em]
\midrule
\textbf{Task} & \textbf{Covariance} & \textbf{RMSE ($\downarrow$)} & \textbf{CRPS ($\downarrow$)} & \textbf{Marginal NLPD ($\downarrow$)} & \textbf{Joint NLPD ($\downarrow$)} \\
\midrule
Gravitational waves (3 splits) & Fixed & $-0.0066$ & $-0.0039$ & $-0.1165$ & $-0.6257$ \\
Gravitational waves (3 splits) & Learned & $-0.0021$ & $-0.0009$ & $-0.2504$ & $-3.1629$ \\
Macrocycles (5 folds) & Fixed & $+0.0018$ & $+0.0013$ & $+0.0052$ & $+0.0040$ \\
Macrocycles (5 folds) & Learned & $-0.0023$ & $-0.0017$ & $-0.0099$ & $-0.0100$ \\
\bottomrule
\end{tabular*}

\vspace{0.7em}

\begin{tabular*}{\textwidth}{@{\extracolsep{\fill}}llrrrr@{}}
\toprule
\multicolumn{6}{l}{\cellcolor{black!7}\textbf{b.\ Neural spike-train classification (refitted minus ordinary, 5 grouped folds)}} \\[-0.2em]
\midrule
\textbf{Task} & \textbf{Covariance} & \textbf{Log Loss ($\downarrow$)} & \textbf{Brier ($\downarrow$)} & \textbf{AUROC ($\uparrow$)} & \textbf{Accuracy ($\uparrow$)} \\
\midrule
Binary & Fixed event-time & $-0.0026$ & $-0.0012$ & $+0.0075$ & $+0.0089$ \\
Four-way (OVR) & Fixed event-time & $-0.0066$ & $-0.0035$ & $+0.0050$ & $+0.0125$ \\
\bottomrule
\end{tabular*}
\end{table}

\begin{figure}[h!]
\centering
\includegraphics[width=0.58\textwidth]{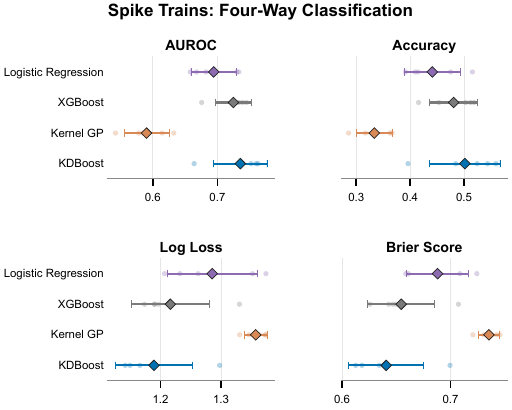}
\caption{\textbf{Four-way retinal spike-train classification.} Held-out AUROC, accuracy, log loss and Brier score across five neuron-group-disjoint folds comparing logistic regression, XGBoost, kernel GP and native softmax KDBoost (coupled per-class trees with Laplace predictive-variance marginalisation). Light points show individual folds; diamonds and horizontal bars denote mean $\pm$ s.d.}
\label{fig:supp_neural_fourway}
\end{figure}

\begin{table}[h!]
\centering
\caption{\textbf{Distribution-shift stress tests against concatenated-representation XGBoost with post-hoc uncertainty.} Values are mean $\pm$ s.d.\ across splits. Post-hoc baselines form predictive uncertainty from out-of-fold training residuals (Gaussian or split-conformal 90\% intervals, and empirical residual covariance for multivariate gravitational waves). Boldface indicates the best result in each shift regime.}
\label{tab:supp_shift_stress}
\scriptsize
\setlength{\tabcolsep}{5pt}
\renewcommand{\arraystretch}{1.15}

\begin{tabular*}{\textwidth}{@{\extracolsep{\fill}}llrrrrr@{}}
\toprule
\multicolumn{7}{l}{\cellcolor{black!7}\textbf{a.\ European GDP: paired five-split comparison with concatenated coordinates}} \\[-0.2em]
\midrule
\textbf{Regime} & \textbf{Model} & \textbf{RMSE ($\downarrow$)} & \textbf{NLPD ($\downarrow$)} & \textbf{CRPS ($\downarrow$)} & \textbf{90\% CE} & \textbf{Conformal 90\% CE} \\
\midrule
Random & XGBoost + $(\mathrm{lon},\mathrm{lat})$ & $\mathbf{0.154\pm0.013}$ & $\mathbf{-0.436\pm0.063}$ & $\mathbf{0.085\pm0.005}$ & $+0.027\pm0.031$ & $+0.027\pm0.037$ \\
       & KDBoost & $0.157\pm0.024$ & $-0.264\pm0.043$ & $0.093\pm0.006$ & $+0.092\pm0.011$ & -- \\
\addlinespace[0.3em]
Spatial block & XGBoost + $(\mathrm{lon},\mathrm{lat})$ & $0.209\pm0.036$ & $-0.073\pm0.250$ & $0.116\pm0.018$ & $-0.080\pm0.047$ & $-0.076\pm0.053$ \\
              & \textbf{KDBoost} & $\mathbf{0.169\pm0.044}$ & $\mathbf{-0.215\pm0.113}$ & $\mathbf{0.100\pm0.016}$ & $+0.088\pm0.027$ & -- \\
\addlinespace[0.3em]
Country & XGBoost + $(\mathrm{lon},\mathrm{lat})$ & $0.186\pm0.063$ & $-0.132\pm0.660$ & $0.109\pm0.050$ & $-0.060\pm0.214$ & $-0.060\pm0.197$ \\
        & \textbf{KDBoost} & $\mathbf{0.179\pm0.043}$ & $\mathbf{-0.199\pm0.128}$ & $\mathbf{0.105\pm0.021}$ & $+0.076\pm0.054$ & -- \\
\bottomrule
\end{tabular*}

\vspace{0.7em}

\begin{tabular*}{\textwidth}{@{\extracolsep{\fill}}lrrrrrr@{}}
\toprule
\multicolumn{7}{l}{\cellcolor{black!7}\textbf{b.\ Macrocycle permeability: five-cluster ECFP4 chemical-space shift}} \\[-0.2em]
\midrule
\textbf{Model} & \textbf{RMSE ($\downarrow$)} & \textbf{MAE ($\downarrow$)} & \textbf{NLPD ($\downarrow$)} & \textbf{CRPS ($\downarrow$)} & \textbf{90\% CE} & \textbf{Conformal 90\% CE} \\
\midrule
Multi-Kernel GP (6 repr.) & $1.067\pm0.167$ & $0.697\pm0.121$ & $\mathbf{1.514\pm0.133}$ & $0.553\pm0.065$ & $+0.039\pm0.030$ & -- \\
XGBoost + PCA (post-hoc) & $1.094\pm0.171$ & $0.681\pm0.087$ & $1.529\pm0.157$ & $0.554\pm0.063$ & $+0.035\pm0.037$ & $+0.015\pm0.034$ \\
\textbf{KDBoost} & $\mathbf{1.063\pm0.186}$ & $\mathbf{0.653\pm0.067}$ & $1.529\pm0.211$ & $\mathbf{0.521\pm0.060}$ & $+0.038\pm0.031$ & -- \\
\bottomrule
\end{tabular*}

\vspace{0.7em}

\begin{tabular*}{\textwidth}{@{\extracolsep{\fill}}lrrrr@{}}
\toprule
\multicolumn{5}{l}{\cellcolor{black!7}\textbf{c.\ Gravitational waves: physical-regime extrapolation (3 extreme-regime holdouts)}} \\[-0.2em]
\midrule
\textbf{Model} & \textbf{Joint RMSE ($\downarrow$)} & \textbf{Marginal CRPS ($\downarrow$)} & \textbf{Joint NLPD ($\downarrow$)} & \textbf{90\% CE} \\
\midrule
XGBoost + WavePCA (post-hoc cov.) & $1.114\pm1.038$ & $0.823\pm0.787$ & $157.27\pm232.11$ & $-0.504\pm0.314$ \\
\textbf{Multivariate KDBoost} & $\mathbf{0.600\pm0.401}$ & $\mathbf{0.331\pm0.232}$ & $\mathbf{36.15\pm55.29}$ & $\mathbf{-0.237\pm0.171}$ \\
\bottomrule
\end{tabular*}
\end{table}

\begin{figure}[h!]
\centering
\includegraphics[width=\textwidth]{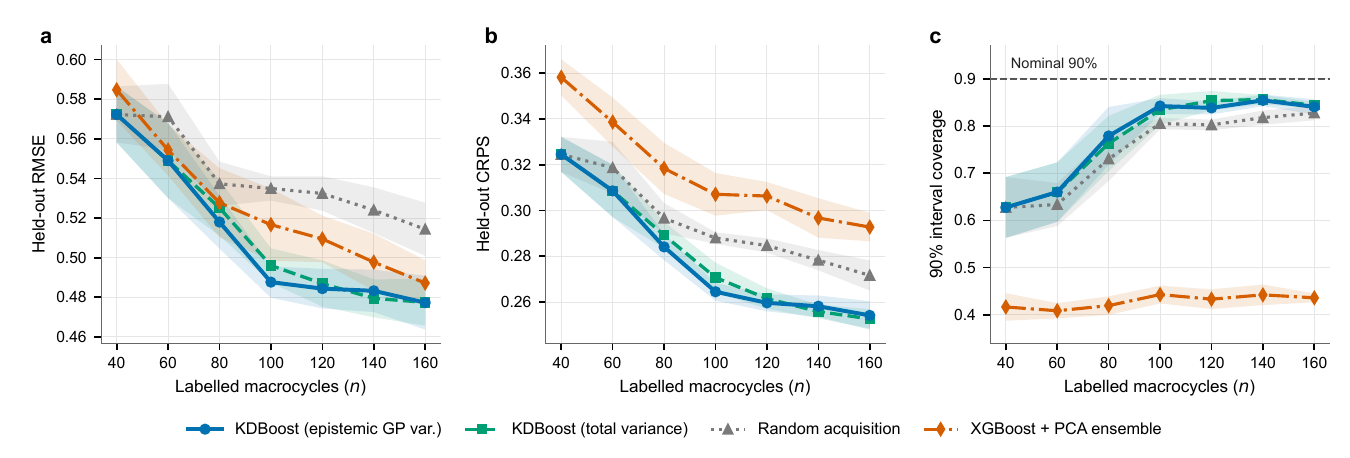}
\caption{\textbf{Sequential active learning on macrocycle permeability.} Held-out RMSE (\textbf{a}), CRPS (\textbf{b}) and empirical 90\% prediction-interval coverage (\textbf{c}) as labelled training size increases from $n = 40$ to $160$ in batches of $20$ (mean $\pm$ s.e.\ across five seeds; pool size $350$, test size $350$, restricted to exact uncensored measurements). Uncertainty-guided acquisition with KDBoost reaches an RMSE of $0.488$ by $n = 100$ using epistemic Gaussian-process variance ($k_{**} - \mathbf{k}_*^{\mathsf T}\boldsymbol{\Sigma}^{-1}\mathbf{k}_*$), whereas the five-member bootstrap XGBoost + PCA ensemble requires $n = 160$ ($0.487$) and remains severely under-covered ($41$--$44\%$ at the nominal 90\% level; NLPD $5.47$--$6.74$ versus $0.70$--$0.72$ for KDBoost at $n = 160$).}
\label{fig:supp_active_learning}
\end{figure}

\begin{table}[h!]
\centering
\caption{\textbf{Model settings, Fisher shrinkage and runtime summary across benchmarks.} Mean wall-clock training times are measured single-threaded on CPU.}
\label{tab:supp_hyperparams}
\scriptsize
\setlength{\tabcolsep}{4.5pt}
\renewcommand{\arraystretch}{1.15}

\begin{tabular*}{\textwidth}{@{\extracolsep{\fill}}lcccccccr@{}}
\toprule
\textbf{Benchmark} & \textbf{Response} & \textbf{Rounds $T$} & \textbf{Depth} & \textbf{$\alpha_\mu / \alpha_\eta$} & \textbf{Leaf ridge $\lambda$} & \textbf{Kernel int.\ $k$} & \textbf{GP warm-start} & \textbf{Time / fold} \\
\midrule
European GDP & Scalar Gaussian & 40 & 2 & $0.5 / 0.1$ & $10^{-3}$ & 4 & No & $\sim 1$\,s \\
Macrocycles ($n\le 512$) & Scalar Gaussian & 80 & 3 & $1.0 / 0.25$ & $5.0 / 25.0$ & 10 & Yes & $21.4$\,s \\
Macrocycles (full $n\approx 2{,}465$) & Scalar Gaussian & 200 & 4 & $1.0 / \text{--}$ & $5.0$ & 60 & Yes & $76.7$\,s \\
Gravitational waves & 6-output Gaussian & 40 & 2--3 & $1.0 / \text{--}$ & $0$ & 4 ($\mathbf{B},\mathbf{R}$) & No & $2.7$\,s \\
Neural spike trains (binary) & Bernoulli Laplace & 24 & 2 & $1.0 / \text{--}$ & $10^{-3}$ & Fixed & No & $0.4$\,s \\
Neural spike trains (four-way) & Softmax Laplace & 30 & 3 & $1.0 / \text{--}$ & $2.0$ & Fixed & No & $27.5$\,s \\
\bottomrule
\end{tabular*}
\end{table}

\end{document}